\documentclass[runningheads]{llncs}

\usepackage{arxiv}

\usepackage{eccvabbrv}

\usepackage{multirow}
\usepackage{graphicx}
\usepackage{booktabs}
\usepackage{subcaption}
\usepackage{wrapfig}
\usepackage{makecell}
\usepackage{enumitem}

\usepackage[accsupp]{axessibility}  

\usepackage{hyperref}

\usepackage{orcidlink}

\begin{document}
\title{RestoreAnyone: Reference-Guided Face Video Restoration with Zero-Shot Identity Adaptation} 

\titlerunning{RestoreAnyone}

\author{Ziyan Chen\inst{1,2}\and
Liangbin Xie\inst{1} \and
Yihao Liu\inst{3}\and 
Zheyuan Li\inst{1}\and 
Fanghua Yu\inst{1}\and
Shihao Zou\inst{1}\and
Chao Dong\inst{1}\thanks{Corresponding author.}
}

\authorrunning{Z.~Chen et al.}

\institute{Shenzhen Institutes of Advanced Technology, Chinese Academy of Sciences \and
University of Chinese Academy of Sciences \and
Shanghai AI Laboratory, Shanghai, China}

\maketitle
\begin{figure}[h]
    \vspace{-1.5em}
    \centering
    \includegraphics[width=1\linewidth]{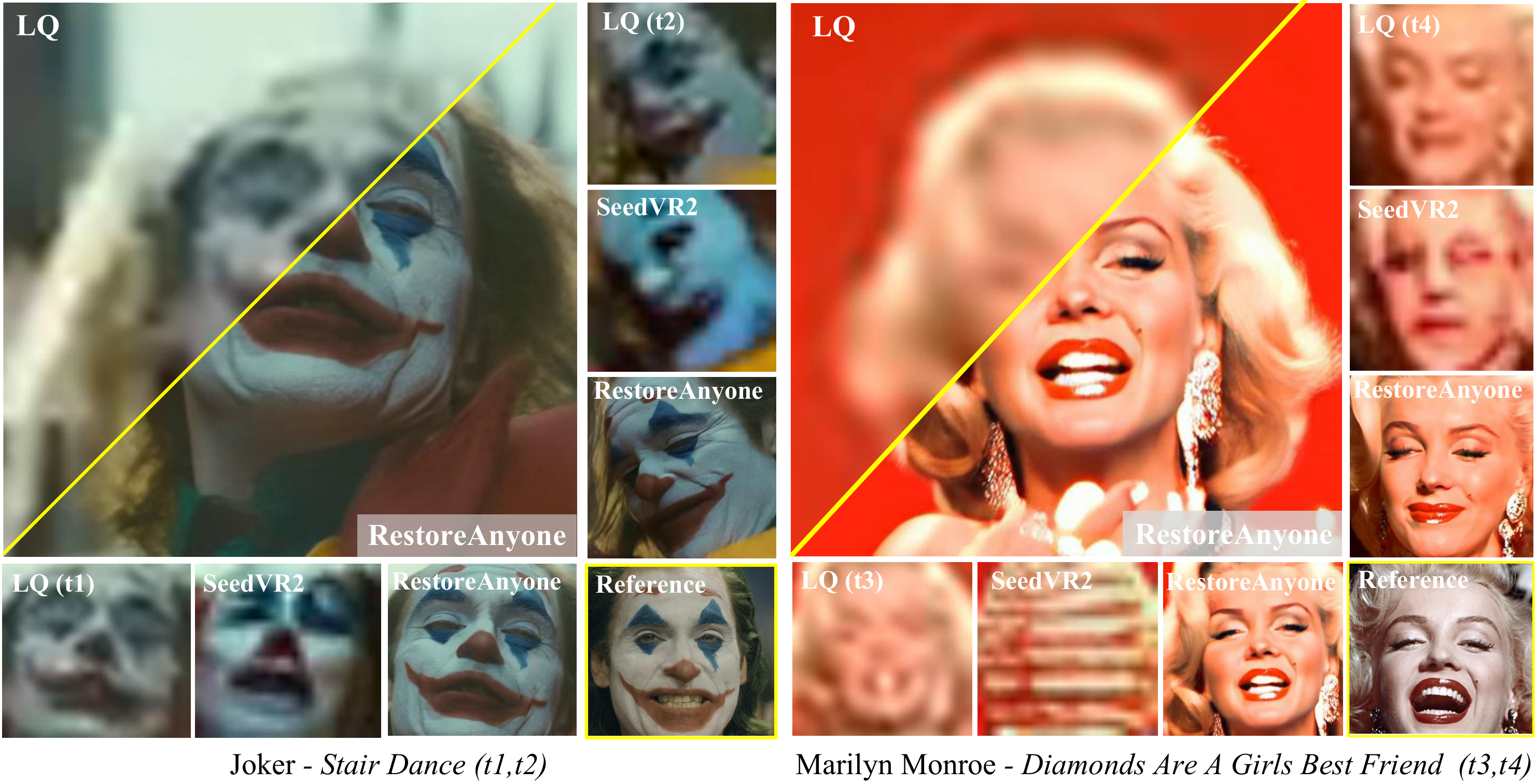}
    \vspace{-2em}
    \captionof{figure}{
    We present \textbf{RestoreAnyone}, a reference-guided face video restoration model designed to address the challenges of facial structural collapse or fatal identity drift issues in real-world video restoration.
    }
    \vspace{-3em}
    \label{fig:teaser}
\end{figure}

\begin{abstract}
Despite rapid progress in video restoration, general-purpose restoration models still fail disproportionately on faces, manifesting as structural distortions and identity drift that render the outputs practically unusable.
To address this bottleneck, we propose a scalable Reference-guided Face Video Restoration (Ref-FVR) framework, namely RestoreAnyone, that leverages reference images to restore high-quality and identity-preserving faces in videos. Specifically, we introduce two key components: weight-shared temporal concatenation to propagate reference priors across frames, and uncertainty-aware attention gating for adaptive reference modulation.
To establish a benchmark for the newly formulated Ref-FVR task, 
we introduce a large-scale benchmark, namely MovieID. Its training set consists of 32k face clips spanning 2.5k identity groups with diverse reference--clip pairs.
Extensive experiments demonstrate consistent improvements over state-of-the-art methods, with up to 49.5\% relative gain in identity temporal consistency.
Importantly, RestoreAnyone shows its zero-shot identity adaptation capability, serving as a plug-and-play face restoration module for general video restoration pipelines, converting face-degraded outputs into deployment-ready results.
Project is available at \url{ziyannchen.github.io/projects/RestoreAnyone}.
\end{abstract}
    
\vspace{-6mm}
\section{Introduction}
\label{sec:intro}
\vspace{-2mm}
Although general video restoration has achieved remarkable progress driven by powerful generative models~\cite{seedvr, seedvr2, flashvsr, DOVE}, real-world face video restoration remains a critical bottleneck. Existing video restoration methods can often restore most regions of an input video, yet they frequently struggle with facial areas. Such failures are particularly problematic because human perception is highly sensitive to facial distortions. This challenge is further exacerbated by the fact that faces in real-world videos are both ubiquitous and often small, making them easy to overlook during restoration: based on our statistics\footnote{\scriptsize Statistics from randomly sampled 500 videos from YouTube Daily Trending across 10 regions.}, over 89\% videos contain faces, and more than 90\% of detected faces occupy less than 5\% of the frame area.
As a result, even when the majority of a video is well restored, severe artifacts in small face regions can render the entire clip unacceptable. This phenomenon reflects a typical wooden barrel effect, where the weakest component determines the overall performance. As illustrated by the real-world examples in Fig.~\ref{fig:teaser}, the general video restoration method SeedVR2~\cite{seedvr2} suffers from facial structural collapse (t3) and severe identity drift (t1, t2, t4), highlighting the limitations of existing approaches.

Prior work has attempted to address similar challenges through Face Image Restoration (FIR)~\cite{GFPGAN,DiffBIR} and Reference-guided FIR (Ref-FIR)~\cite{RestorerID,RefLDM,Gen2Res,FaceMe,PGDiff}. However, these methods often fail to faithfully follow reference guidance~\cite{PGDiff,RefLDM, FaceMe, RestorerID} or struggle to preserve fine-grained facial details~\cite{FaceMe,RestorerID}, limiting their effectiveness in restoring intricate characters in real-world films and streaming media. To overcome these deeply coupled challenges, the missing information must be explicitly supplemented. Introducing a high-quality reference image offers a definitive solution: it acts as an identity anchor during character movement to prevent drift, and provides deterministic high-frequency priors to reconstruct structurally collapsed faces in long shots. However, \textit{how to equip FVR approaches with reference images remains largely underexplored.} 

This challenge motivates us to formulate Reference-guided FVR (Ref-FVR), which aims to restore face videos with faithful reference adherence and can serve as a face-specialized enhancement module for general video restoration models.
Compared with image-based face restoration, Ref-FVR introduces substantially greater complexity in both spatial dynamics (diverse scenes) and temporal dynamics (complex motions). In addition, commonly adopted techniques, e.g., pixel-space identity loss~\cite{IP-FVR,RefLDM} and few-shot learning~\cite{IP-FVR,Gen2Res}, introduce significant computational overhead and memory consumption when applied to video sequences, posing serious scalability challenges. 
Training data becomes another bottleneck, no existing publicly available FVR datasets is specifically designed for reference-guided restoration with reference--clip pairs.
Furthermore, current datasets are heavily biased toward simple frontal close-ups~\cite{VFRxBenchmark, VFHQ}, limiting their ability to reflect diverse scenes and complex motion patterns present in real-world settings.

To address these issues, we propose RestoreAnyone, \textit{a Ref-FVR framework that restores high-quality faces while preserving fine-grained identity consistency}.  
Specifically, we introduce weight-shared temporal concatenation to propagate reference priors across frames without expensive identity supervision. 
We then propose uncertainty-aware token-wise attention gating for adaptive reference modulation.
This design eliminates the need for per-identity finetuning, thus enables zero-shot identity adaptation to unseen identities and integrate seamlessly into existing video restoration pipelines.
To establish a benchmark for this task, we curate MovieID to fill the critical data gap for the underexplored Ref-FVR task. MovieID is a comprehensive movie-level benchmark containing 32k high-quality video clips from 2.5k distinct identities. 
The scale and diversity of MovieID enable systematic evaluation of reference following and zero-shot identity adaptation under real-world cross-scene scenarios.

Our contributions are summarized as follows:
\begin{itemize}
    \item We propose \textbf{RestoreAnyone}, a Ref-FVR framework that restores high-quality, identity-preserving faces. An uncertainty-aware token-wise attention gating mechanism is introduced to adaptively modulate reference priors, enabling robust reference-guided restoration.
    \item We introduce \textbf{MovieID}, a large-scale benchmark for the newly formulated Ref-FVR task, filling a critical data gap for identity-preserving face video restoration research. Its scale and diversity also enables zero-shot identity adaptation without per-identity finetuning.
    \item Extensive experiments demonstrate that our method achieves state-of-the-art performance, improving video identity consistency by 49.5\% while effectively resolving severe facial degradation failures.
\end{itemize}

\section{Related Work}
\label{sec:related_work}

\noindent\textbf{General Video Restoration } Recent work has advanced general video restoration driven by diffusion models~\cite{seedvr}. To improve computational efficiency, more recent approaches accelerate multi-step diffusion into single-step or few-step processes~\cite{seedvr2, flashvsr, DOVE}. While these general-purpose methods perform well across diverse scenarios, they often struggle with frames containing human faces, leading to identity drift or structural collapse. Such artifacts severely degrade visual quality and can render the restored videos unusable in real-world applications.

\noindent\textbf{Face Restoration } Compared with general restoration tasks, face restoration requires higher visual fidelity since humans are particularly sensitive to facial artifacts. To improve restoration quality, many works leverage powerful generative priors. In FIR, generative models such as StyleGAN~\cite{StyleGAN}, VQGAN~\cite{VQGAN}, and Stable Diffusion~\cite{StableDiffusion} have been used to synthesize high-quality facial textures. Recent studies attempt to extend these approaches to video scenarios. For example, VFHQ~\cite{VFHQ} introduced a large-scale face video dataset, while KEEP~\cite{KEEP} and PGTFormer~\cite{PGTFormer} improved temporal consistency using codebook priors from CodeFormer~\cite{CodeFormer}. SVFR~\cite{SVFR} further leverages Stable Video Diffusion priors to enhance visual quality and temporal coherence. However, despite improved temporal consistency within clips, these methods often suffer from identity shifts when scene conditions or degradations change.

\noindent\textbf{Reference-Guided Face Restoration.} The ill-posed nature of non-reference face restoration, together with the quality–fidelity tradeoff in generative training, often leads to identity inconsistency in restored faces. To improve identity fidelity, recent works introduce reference images as guidance priors. For example, RestorerID~\cite{RestorerID} adopts a finetuning-based strategy on generative face priors to incorporate reference guidance. Building on IP-Adapter~\cite{IPAdapter} and PhotoMaker~\cite{PhotoMaker}, FaceMe~\cite{FaceMe} proposes a trainable identity encoder integrated via decoupled cross-attention for zero-shot Ref-FIR. Ref-LDM incorporates reference information through a cached KV mechanism, but at the cost of reduced computational efficiency. Moreover, most existing methods are designed for personal photographs with limited real-world variations. In the FVR setting, a concurrent work~\cite{IP-FVR} performs few-shot adaptation using personalized LoRA modules, but its reliance on per-identity finetuning limits scalability in large-scale applications.
\vspace{-0.5em}
\section{Preliminary}
\noindent{\textbf{Text-to-Video Foundation Model }} Our approach builds upon a pretrained text-to-video (T2V) foundation model~\cite{Wan2.1}, which comprises three main components: a causal 3D Variational Autoencoder (VAE)~\cite{VAE}, a transformer-based latent diffusion model (DiT)~\cite{DiT}, and a T5-based text encoder~\cite{T5}. The model is trained under the Rectified Flow framework~\cite{RectifiedFlow}, where the generative process is formulated as a linear trajectory between the data distribution $p_0$ and a standard normal distribution $p_1$. Given a clean latent sample $z_0 \sim p_0$ and its noisy counterpart $z_t$ at timestep $t \in [0,1]$, with $\epsilon \sim \mathcal{N}(0,1)$, the model learns to predict the velocity field using Conditional Flow Matching (CFM)~\cite{CFM} with text condition $c_\text{txt}$. The training objective is defined as:
\begin{equation}
\min_{\theta} \mathbb{E}_{t,z_0,\epsilon}\|v_\theta(z_t,t,c_\text{txt})-(z_1-z_0)\|_2^2.
\end{equation}

\begin{figure}[t]
    \centering
    \vspace{-1em}
    \includegraphics[width=\linewidth]{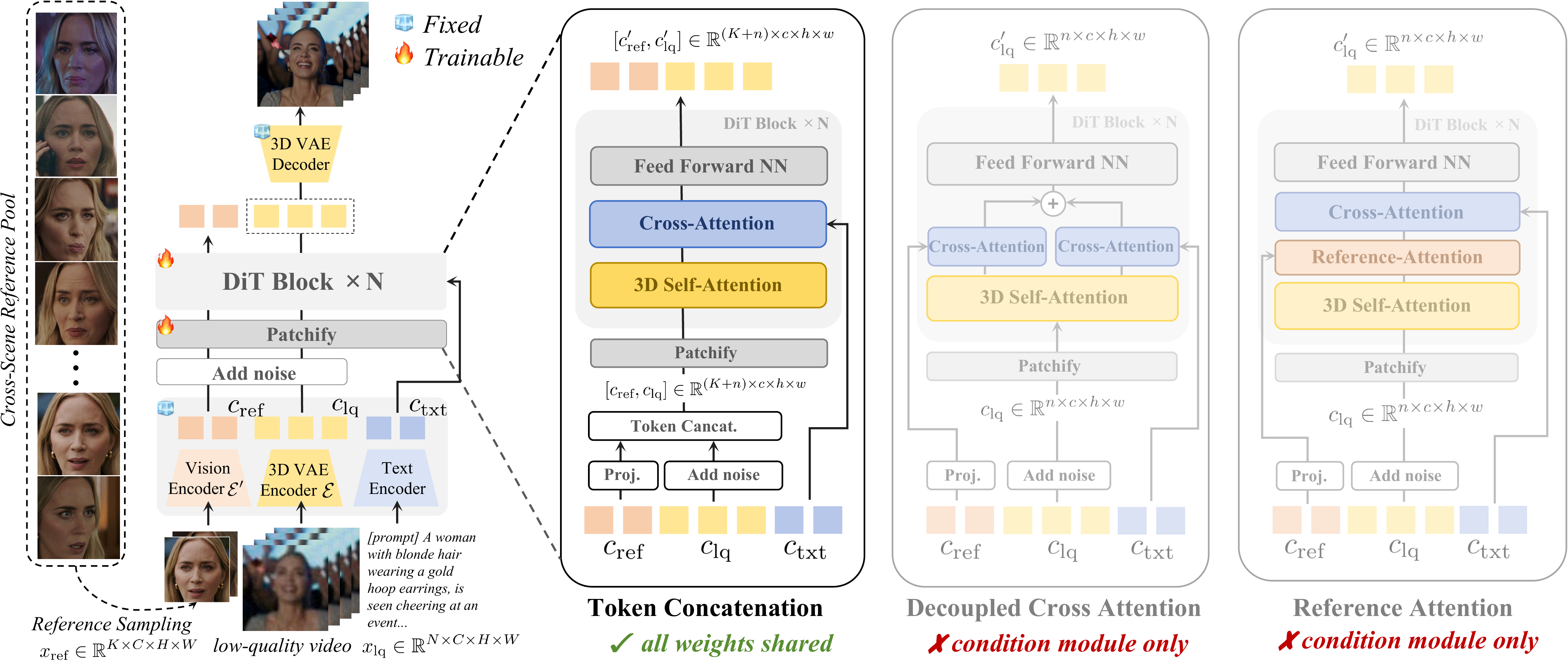}
    \caption{\textbf{Left}: Pipeline of RestoreAnyone. \textbf{Right}: We compare introduced temporal concatenation with two variants and find that it is significantly more effective than the other two designs, i.e. decoupled cross attention and reference attention. Temporal concatenation models reference and low-quality images within a shared representation space. It enables robustly restore fine-grained identity details while avoiding computationally expensive pixel-space gradients from identity loss supervision.
} 
  \label{fig:architecture}
  \vspace{-1.2em}
\end{figure}

\noindent{\textbf{Face Video Restoration }} We adapt the above T2V foundation model into a \textit{generic} FVR framework to maintain strong generalization capability. Given the pretrained 3D VAE encoder–decoder pair $(\mathcal{E}, \mathcal{D})$, a Low-Quality (LQ) input video $x \in \mathbb{R}^{N\times C\times H\times W}$ is first encoded into its latent representation $c_\text{lq} = \mathcal{E}(x) \in \mathbb{R}^{n\times h\times w\times d}$. Together with the text condition $c = (c_\text{txt}, c_\text{lq})$, the FVR model aims to predict a denoised latent $\hat{z}_0$, which is subsequently decoded to produce a High-Quality (HQ) video $\hat{y} = \mathcal{D}(\hat{z}_0) \in \mathbb{R}^{N\times C\times H\times W}$. Following~\cite{SimpleGVR}, we concatenate the noisy latent $z_t$ and the LQ latent $c_\text{lq}$ along the \textit{channel dimension}, formulated as $\texttt{cat}[z_t, c_\text{lq}]\in \mathbb{R}^{n\times h\times w\times 2d}$, as the input to diffusion model (DiT) at each time step and fully fine-tune the model for restoration.

\section{Reference-Guided Face Video Restoration}

The goal of the Ref-FVR task is to incorporate reference images into the restoration process to produce identity-faithful results. Let the reference images be $x_\text{ref}\in \mathbb{R}^{K\times C\times H\times W}$. Their latent representations are denoted as $c_\text{ref}=\mathcal{E}'(x_\text{ref})\in \mathbb{R}^{K\times h\times w\times d}$, where $\mathcal{E}'$ encodes reference features. The Ref-FVR model then aims to estimate an HQ video $\hat{y}$ conditioned on $c=(c_\text{txt}, c_\text{lq}, c_\text{ref})$. Accordingly, a key challenge lies in designing an effective conditioning mechanism that enables scalable and efficient identity guidance, ensuring both high-quality face restoration and fine-grained identity consistency.

\vspace{-1em}
\subsubsection{Temporal Concatenation } 
\begin{figure}[t]
    \begin{minipage}[t]{.59\linewidth}
    \centering
    \includegraphics[width=\linewidth]{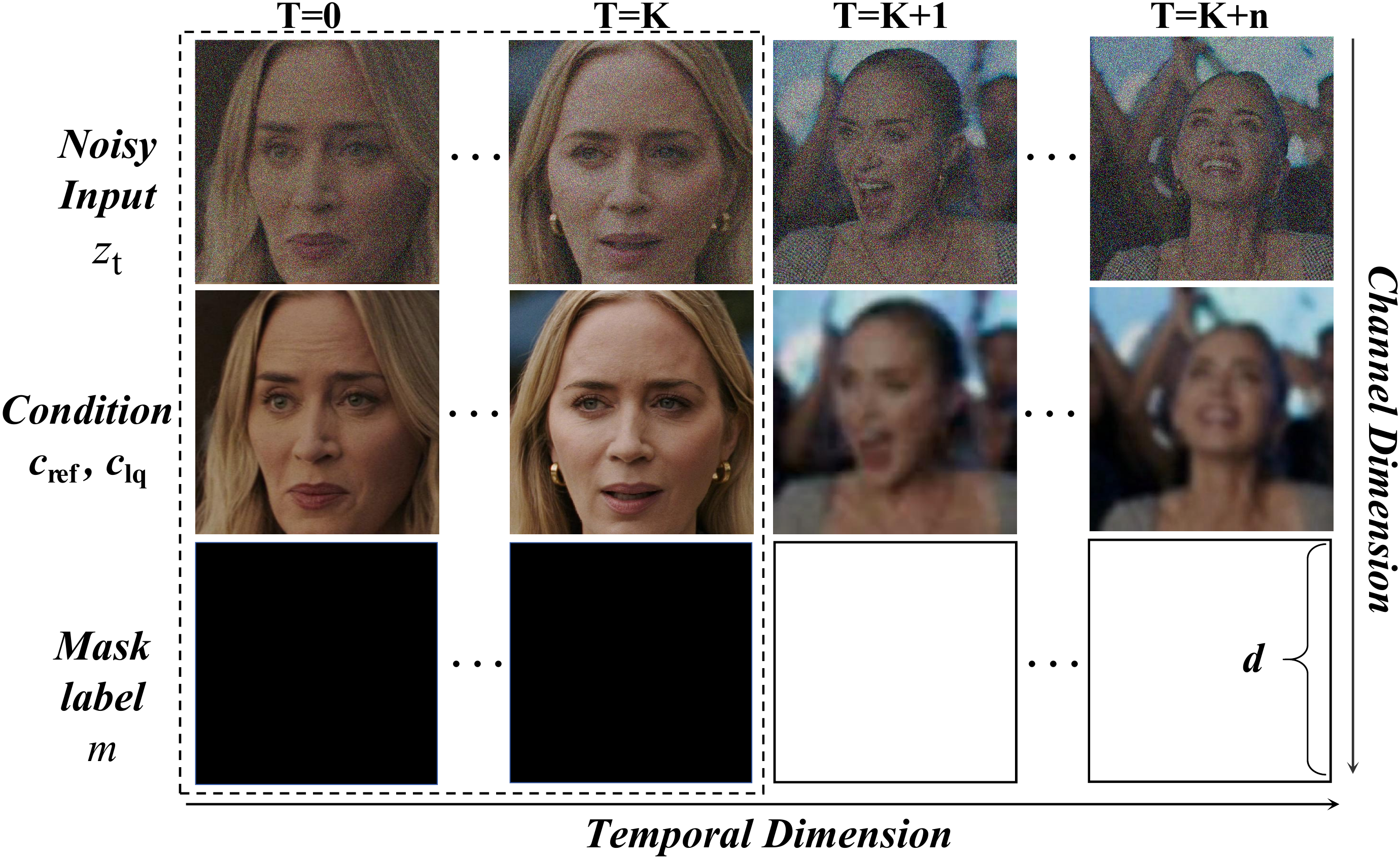}
    \vspace{-1.5em}
    \caption{Temporal concatenation and mask partitioning. }\label{fig:temporal_cat}
    \end{minipage}
    \hfill
    \begin{minipage}[t]{.4\linewidth}
    \centering
        \includegraphics[width=\linewidth]{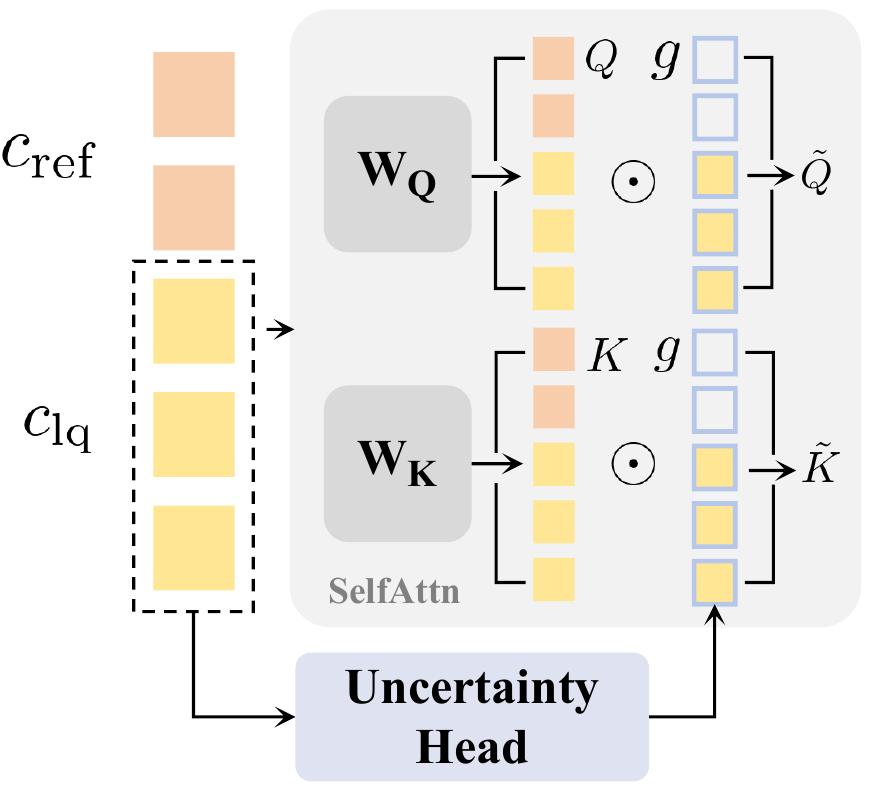}
    \vspace{-1.5em}
    \caption{Uncertainty-aware Token-wise Attention Gating. }
    \end{minipage}
  \vspace{-1em}
\end{figure}

Inspired by ~\cite{Wan2.1, VACE}, we adopt a temporal concatenation mechanism for reference integration, where LQ video tokens $c_\text{lq}$ and reference tokens $c_\text{ref}$ are concatenated along the temporal dimension. To enable this design, we reuse the 3D VAE encoder as the reference vision encoder, i.e., $\mathcal{E}' := \mathcal{E}$.
As shown in Fig.~\ref{fig:temporal_cat}, we prepend the reference latents to the video sequence along the temporal dimension and concatenate $(z_t,c_\text{lq},m)$ along the channel dimension, where the mask $m$ distinguishes reference latents from LQ video latents.
Since the two streams are mixed within a unified temporal sequence after concatenation, we first expand $c_\text{ref}$ to the same $3d$ channel dimension as $(z_t,c_\text{lq},m)$, and then append a mask label $m$ along the channel dimension to explicitly indicate whether a token comes from the reference or the input video, 
The resulting input representation is formulated as $\texttt{cat}[c_\text{ref},(z_t,c_\text{lq},m)]\in \mathbb{R}^{(K+n)\times h\times w\times 3d}$. This unified representation enables reference and LQ features to be jointly modeled within a shared feature space. 

As illustrated in Fig.~\ref{fig:architecture}, we conduct a comprehensive comparison with two other widely adopted reference integration alternatives: 
\begin{itemize}[itemsep=0pt, parsep=0pt, topsep=0pt, partopsep=0pt]
    \item \textit{Decoupled Cross-Attention}~\cite{IPAdapter,FaceMe,CompositeContext,RestorerID,IP-FVR} treats the reference condition as an additional prompt, where the reference condition $c_\text{ref}$ is incorporated through a parallel cross-attention branch alongside the text condition $c_\text{txt}$. 
    \item \textit{Reference Attention}~\cite{DreamActor-H1} extends this by sequentially applying the reference-attention for reference condition $c_\text{ref}$ and cross-attention for text condition $c_\text{txt}$ after the 3D self-attention layer.
\end{itemize}

Compared with two alternatives discussed above, our temporal concatenation mechanism places the reference tokens $c_{\text{ref}}$ and LQ video tokens $c_{\text{lq}}$ in a unified temporal sequence, enabling full weight sharing throughout the network and joint denoising in a single forward pass. 
We find that this design offers two key advantages: 
(1) The unified representation facilitates effective parameter sharing and encourages the model to learn fine-grained identity correspondences between the reference and degraded facial features, which is crucial for high-quality face restoration and precise identity consistency. 
(2) As a consequence, the model can effectively preserve identity without relying on explicit identity-loss supervision~\cite{IP-FVR,RefLDM}, thereby avoiding the additional training overhead introduced by identity-loss-based objectives and improving computational efficiency. 

\vspace{-1em}
\subsubsection{Uncertainty-aware Token-wise Attention Gating (UTAG) } We observe that under dual-condition guidance of $c_\text{ref}$ and $c_\text{lq}$ the model tends to adopt a shortcut which primarily follows the LQ video condition while under-utilizing the information-rich reference image. This behavior often leads to suboptimal restoration quality and insufficient preservation of identity-specific and high-frequency details from the reference. To mitigate this issue, we introduce a token-wise attention gating mechanism that modulates self-attention by rescaling the query and key representations with a learned, token-wise coefficient. 
Specifically, a lightweight learnable CNN applied to the LQ latents $c_\text{lq}$ predicts a single-channel token-wise gating map, whose complementary value is used as the LQ gate:
\begin{equation}
    g_\text{lq}=1-\text{GatingHead}(c_\text{lq}),
\end{equation}
Because the self-attention sequence contains both reference and LQ tokens, we assign unit gates to the reference tokens and form the full gate as $g_\text{ref}=\mathbf{1}$ and $g=\texttt{cat}[g_\text{ref},g_\text{lq}]$.
After flattening the temporal and spatial dimensions, the resulting gate is broadcast over the attention-head dimension and applied token-wise to the self-attention query and key:
\begin{equation}
    \tilde{Q} = g \odot Q, \qquad \tilde{K} = g \odot K.
\end{equation}
Finally, self-attention is computed using the gated queries and keys:
\begin{equation}
    \text{SelfAttn}(Q,K,V) = \text{softmax}\Big( \frac{\tilde{Q}\tilde{K}^\top}{\sqrt{d}} \Big) V,
\end{equation}
where $K$ and $n$ denote the numbers of reference and LQ frames, respectively, and $d$ denotes the channel dimension of each attention head.

The intuition behind UTAG is that the gating head encodes degradation-dependent uncertainty cues. When the LQ guidance is uncertain, the complementary gate $g_\text{lq}$ suppresses the contribution of the corresponding LQ tokens in query-key interactions, while the reference tokens retain unit gates. This encourages the model to rely more on the reference image and improves detail fidelity to the reference.
With a single-channel token-wise gate, UTAG adds only approximately $3.5$K trainable parameters, corresponding to about $2.5$~ppm ($0.00025\%$) of the $1.42$B-parameter DiT backbone used in our implementation.

\vspace{-1em}
\subsubsection{Image Classifier-Free Guidance}
During inference, we adopt \textbf{i}mage \textbf{C}lassifier-\textbf{F}ree \textbf{G}uidance (iCFG) to control both textual and reference-image conditioning. Specifically, three conditioning settings are considered: $\{(c_\text{ref}, c_\text{txt}), (c_\text{ref}, \varnothing), (\varnothing, \varnothing)\}$, where $\varnothing$ denotes condition-free denoising. The iCFG formulation is given by
\begin{equation}
\begin{aligned}
    z^{c*}_{t-1} &\leftarrow v_{\Theta}(z_t,t,c) \ \ \text{for} \ \ *\in \{(\text{ref}, \text{txt}),(\text{ref}, \varnothing), (\varnothing,\varnothing)\} \\
    z_{t-1} &\leftarrow z_{t-1} +\lambda_1 \cdot (z^{c_\text{ref},c_\text{txt}}_{t-1}- z^{c_\text{ref},\varnothing}_{t-1})+\lambda_2 \cdot (z^{c_\text{ref},\varnothing}_{t-1}-z_{t-1}^{\varnothing, \varnothing}),
\end{aligned}
\end{equation}
where $\lambda_1$ and $\lambda_2$ denote the guidance scales controlling the strength of textual and reference-image conditioning, respectively.

Based on the effectiveness of the above-mentioned designs, our approach naturally supports a variety of conditional face editing/manipulation tasks, as illustrated in Sec.~\ref{sec:extension}. Specifically, the flexible conditioning mechanism enables applications such as zero-shot fine-grained editing, age manipulation, and identity manipulation by adjusting the guidance signals from textual and reference-image conditions. Moreover, the proposed framework can be readily fine-tuned for other reference-guided editing tasks (e.g., face video inpainting), highlighting its versatility across diverse editing scenarios and applications.

\section{MovieID Dataset}
The Ref-FVR training requires paired reference images and high-quality target video clips, where the reference provides identity information for restoring the synthesized low-quality video. 
The key data requirement is not merely the availability of reference frames, but the curation of diverse reference--clip pairs, with reference images capturing 
variations across conditions such as poses, scenes and illuminations. This idea is motivated by real-world Ref-FVR applications, where it is generally impractical to obtain a high-quality reference image of the same identity that exactly matches the target low-quality video. A practical Ref-FVR system must therefore exploit identity cues from reference images in a manner robust to such variations, rather than rely on precisely aligned reference images.
To address this limitation, we introduce the MovieID benchmark, which provides diverse cross-scene reference images for building high-quality paired training and test data. This design better reflects real-world conditions and enables more robust evaluation of Ref-FVR methods.

We collect high-quality, publicly available movies from the internet and follow the processing pipeline of~\cite{VFRxBenchmark} to obtain approximately $\mathcal{O}(600k)$ face clips. The VIDD metric~\cite{VFRxBenchmark} is used to ensure that each clip is dominated by a single individual, while MUSIQ~\cite{MUSIQ} and SER-FIQ~\cite{SER-FIQ} are applied to filter out low-quality samples, resulting in approximately $\mathcal{O}(70k)$ high-quality clips. These clips are then grouped by identity using ArcFace~\cite{ArcFace} embeddings, forming around $\mathcal{O}(3000)$ identity clusters. Reference images are extracted from the highest-quality frame of each clip, and reference–clip training pairs are constructed across different sources to ensure diversity. The dataset is further divided into $2,540$ identity groups with $32k$ clips for \textbf{MovieID-Train}, and 9 identity groups with $77$ clips for \textbf{MovieID-Test}. 
For real-world evaluation, we independently collect $50$ distinct identities with $151$ clips from online videos or old films, denoted as \textbf{MovieID-Real}. These identities are unseen during training, and no identity-specific fine-tuning is performed at inference time. We therefore use MovieID-Real to evaluate zero-shot identity adaptation under real-world conditions.
More processing details and dataset statistics are provided in the supplementary material.

\section{Experiments}
\label{sec:exp}

\begin{figure}[t]
    \centering
    \includegraphics[width=\linewidth]{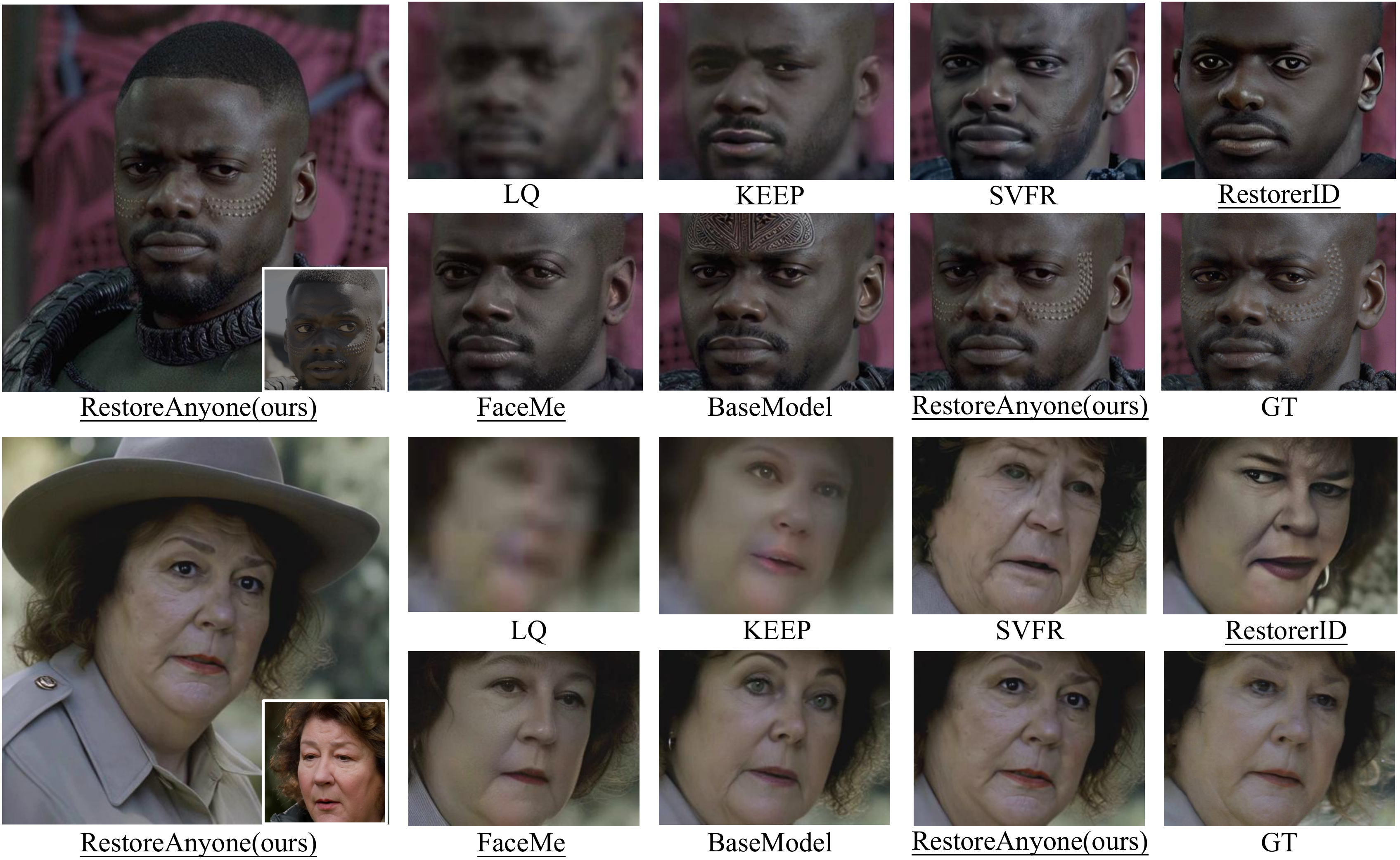}
    \vspace{-1.7em}
    \caption{Qualitative comparison with state-of-the-art methods on MovieID-Test. The reference image is annotated in the white box at the bottom left. \underline{Underline} indicates reference-guided methods. (\textbf{Zoom in for best view})}
  \label{fig:comp_sota}
  \vspace{-1.2em}
\end{figure}

\noindent{\textbf{Metrics and Test Sets} }
To compare our method with state-of-the-art methods, we use a wide range of metrics. 
At image level, commonly-used metrics PSNR, SSIM~\cite{SSIM}, LPIPS~\cite{LPIPS} and MANIQA~\cite{MANIQA} capture general image quality, IDentity-Similarity (IDS) assess frame-level identity-consistency. 
Specifically, we define $\phi(\mathrm{IDS})$ as the proportion of restored frames that satisfy the IDS-based identity-consistency criterion, measuring video-level identity consistency.
We use no-reference IQA metric to evaluate overall image quality.
At video level, FVD~\cite{FVD} assesses spatial and temporal coherence, reflecting the overall video quality.
For test sets, we use the public VFHQ-Test for FVR evaluation, the reference-based MovieID-Test and MovieID-Real as the synthetic and real test sets for Ref-FVR evaluation. All ablation studies are evaluated on MovieID-Test. 
For all test clips, the resolution are fixed to $512$, and the temporal length is truncated to 100 frames for fast inference. 

\begin{figure}[t]
    \centering
    \includegraphics[width=\linewidth]{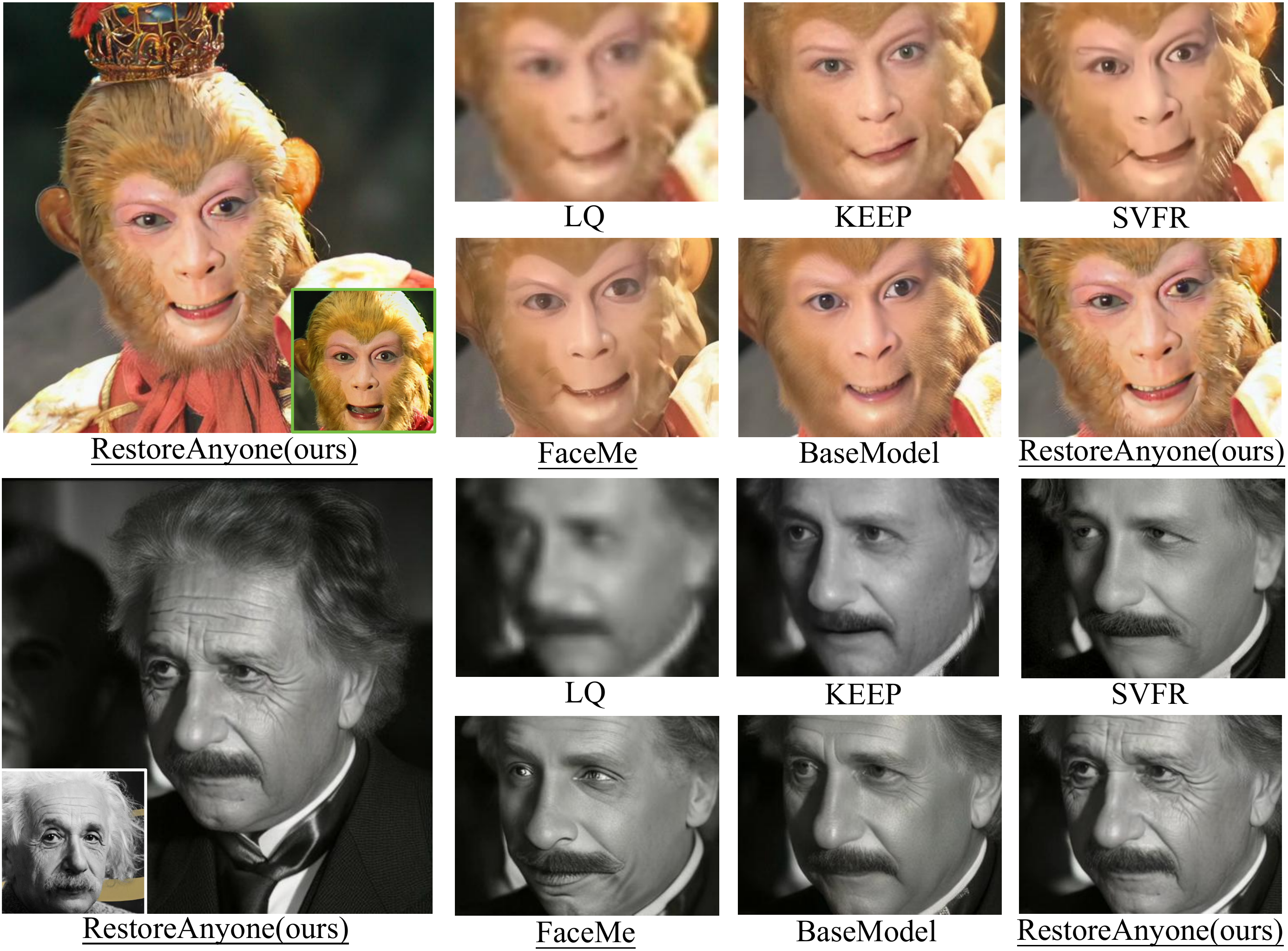}
    \vspace{-1.7em}
    \caption{Qualitative comparison with state-of-the-art methods on MovieID-Real. RestoreAnyone shows its zero-shot identity adaptation ability on unseen identities with accurate semantics and high-frequency details.
    }
  \label{fig:comp_real}
  \vspace{-0.5em}
\end{figure}

\noindent{\textbf{Implementation} }
We select Wan2.1~\cite{Wan2.1} as the T2V model and firstly tune the base model into a FVR BaseModel for 15k training steps on MovieID-Train (32k), together with MUSIQ-score filtered CelebVText (23k) and VFHQ (15k). Then we train the reference-guided models on MovieID-Train (32k) for 15k steps base on the BaseModel using the discussed strategies. In the training stage, we keep the resolution of both the input video and the reference images as 512$\times$512, and an video length N=17 frames to enable fast convergence. We follow degradation settings in~\cite{CodeFormer,VFHQ} to generate the synthetic data for both MovieID-Train and MovieID-Test sets. All experiments are conducted on 8 A6000 NVIDIA GPUs with a batch size of 8 and a learning-rate of 5e-6. 
For sampling in the inference stage, we use 50 denoising steps, set prompt CFG scale $\lambda_1=5.0$ and iCFG scale $\lambda_2=1.0$ in all quantitative results for fast samplings. In qualitative comparison we set $\lambda_2=3.0$ to better highlight advantages of our method and differences with baselines.

\subsection{Comparisons with SOTA Methods}
\noindent{\textbf{Baselines} } 
We compare our proposed RestoreAnyone with methods from three types of tasks: 1) FIR methods: CodeFormer~\cite{CodeFormer},  DiffBIR~\cite{DiffBIR}; 2) Reference-guided FIR methods: RestorerID~\cite{RestorerID}, PGDiff~\cite{PGDiff}, FaceMe~\cite{FaceMe}; 3) FVR methods: PGTFormer~\cite{PGTFormer}, KEEP~\cite{KEEP}, and SVFR~\cite{SVFR}. 

\begin{table}[t]
    \scriptsize
    \centering
    \setlength\tabcolsep{1.5pt}
    \caption{Quantitative comparison of state-of-the-art methods on the proposed reference-based synthetic MovieID-Test. \textcolor{red}{Red} and \textcolor{blue}{blue} mark the best and second best performance, respectively.
    }
    \vspace{-0.9em}
    \begin{tabular}{ccccccccc} 
\toprule
                         & \textbf{Methods}    & \textbf{PSNR↑}            & \textbf{SSIM↑}           & \textbf{LPIPS↓}          & \textbf{MANIQA↑}        & \textbf{IDS↑}            & $\phi$(\textbf{IDS})↑           & \textbf{FVD↓}              \\ 
\hline
\multirow{2}{*}{FIR}     & CodeFormer~\cite{CodeFormer}          & 29.478                   & 0.811                   & 0.449                   & 0.376                   & 0.550                   & 15.6                   & 416.4                    \\
                         & DiffBIR~\cite{DiffBIR}             & 26.889                   & 0.725                   & 0.450                   & \textcolor{blue}{0.457} & 0.462                   & 10.4                   & 1515.6                   \\ 
\hline
\multirow{4}{*}{Ref-FIR} & PGDiff~\cite{PGDiff}              & 26.343                   & 0.737                   & 0.497                   & 0.268                   & 0.427                   & 2.5                    & 1592.7                   \\
                         & RefLDM~\cite{RefLDM}              & 29.308                   & 0.809                   & 0.458                   & 0.256                   & 0.664                   & 44.6                   & 600.2                    \\
                         & RestorerID~\cite{RestorerID}          & 28.539                   & 0.776                   & 0.403                   & \textcolor{red}{0.459}  & 0.677                   & 43.4                   & 749.2                    \\
                         & FaceMe~\cite{FaceMe}              & 29.840                   & 0.798                   & 0.372                   & 0.389                  & 0.724                   & 58.1                   & 358.5                    \\ 
\hline
\multirow{4}{*}{FVR}     & PGTFormer\cite{PGTFormer}           & 29.436                   & 0.808                   & 0.410                   & 0.282                  & 0.650                   & 45.5                   & 292.7                    \\
                         & KEEP\cite{KEEP}                & 29.772                   & \textcolor{blue}{0.817}                   & 0.436                   & 0.301                  & 0.613                   & 30.9                   & 435.7                    \\
                         & SVFR~\cite{SVFR}                & \textcolor{blue}{30.357} & {0.813} & 0.379                   & 0.366                  & 0.724                   & 59.8                   & \textcolor{blue}{129.4}  \\
                         & BaseModel           & 29.966                   & 0.803                   & \textcolor{blue}{0.346} & 0.432                  & \textcolor{blue}{0.737} & \textcolor{blue}{66.3} & 131.5                    \\ 
\hline
Ref-FVR                  & RestoreAnyone(ours) & \textcolor{red}{30.944~} & \textcolor{red}{0.821~} & \textcolor{red}{0.320~} & 0.434~           & \textcolor{red}{0.876~} & \textcolor{red}{99.1~}            & \textcolor{red}{83.7~} 
    \\
\bottomrule
\end{tabular}
    \label{tab:comp_movieid_test}
    \vspace{-1.5em}
\end{table}

\begin{table}[t]
    \scriptsize
    \centering
    \vspace{-0.5em}
    \setlength\tabcolsep{6pt}
    \caption{Quantitative comparison of state-of-the-art methods on MovieID-Real.}
    \vspace{-0.9em}
    \begin{tabular}{ccccc} 
\toprule
                         & \textbf{Methods}                                              & \textbf{MANIQA↑}         & \textbf{IDS↑}           & $\phi_{\text{real}}(\textbf{IDS})$↑           \\ 
\hline
\multirow{2}{*}{FIR}     & CodeFormer~\cite{CodeFormer} & 0.382~                   & 0.485~                  & 51.3~                   \\
                         & DiffBIR~\cite{DiffBIR}       & 0.401~                   & 0.505~                  & 53.6~                   \\ 
\hline
\multirow{4}{*}{Ref-FIR} & PGDiff~\cite{PGDiff}         & 0.265~                   & 0.509~                  & 59.7~                   \\
                         & RefLDM~\cite{RefLDM}         & 0.258~                   & 0.540~                  & 61.6~                   \\
                         & RestorerID~\cite{RestorerID} & 0.308~                   & 0.530~                  & 61.0~                   \\
                         & FaceMe~\cite{FaceMe}         & 0.357~                   & \textcolor{blue}{0.556}~                  & \textcolor{blue}{66.5}~                   \\ 
\hline
\multirow{4}{*}{FVR}     & PGTFormer~\cite{PGTFormer}   & 0.266~                   & 0.499~                  & 52.4~                   \\
                         & KEEP~\cite{KEEP}             & 0.312~                   & 0.495~                  & 50.6~                   \\
                         & SVFR~\cite{SVFR}             & 0.276~                   & 0.536~                  & 60.6~                   \\
                         & BaseModel                                                     & \textcolor{red}{0.436~}  & 0.512~                  & 53.0~                   \\ 
\hline
Ref-FVR                  & RestoreAnyone(ours) & \textcolor{blue}{0.428~} & \textcolor{red}{0.584~} & \textcolor{red}{71.4~}  \\
\bottomrule
\end{tabular}
    \label{tab:comp_movieid_real}
    \vspace{-1em}
\end{table}

\noindent{\textbf{Quantitative comparison} }  
Comparison of the reference-guided synthetic data MovieID-Test is shown in Tab.~\ref{tab:comp_movieid_test}.
Our proposed RestoreAnyone delivers the best overall performance, outperforming state-of-the-art methods by a wide margin across most metrics. Notably, the substantial gains in IDS and $\phi(\text{IDS})$ indicate a marked improvement in identity consistency.

\begin{figure}[t]
    \centering
    \includegraphics[width=0.98\linewidth]{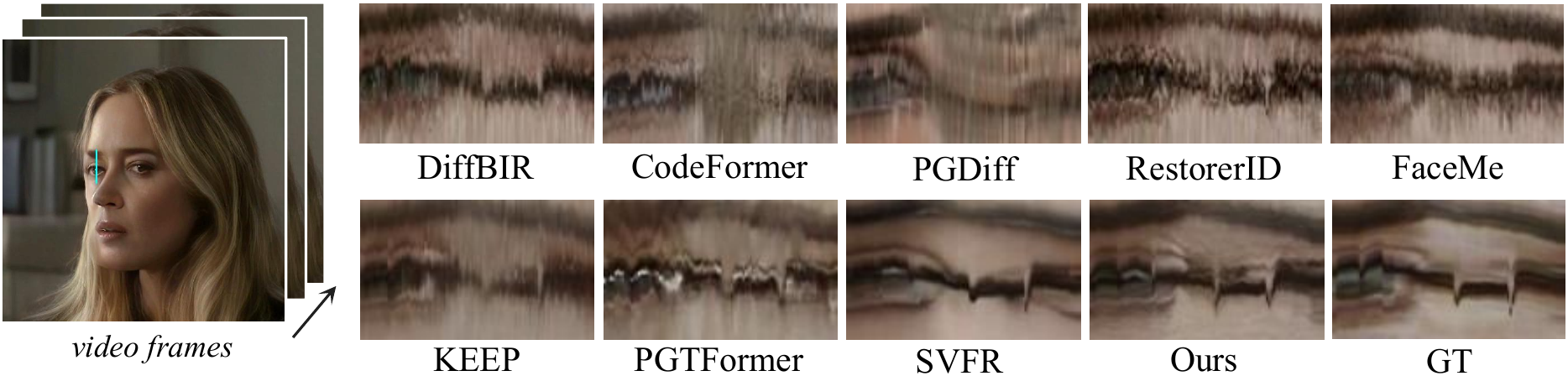}
    \vspace{-0.5em}
    \caption{Temporal stability comparison via temporal stacking. Our method reduces jitter and aligns more closely with the ground truth trajectory. }
  \label{fig:temporal_flicker}
  \vspace{-0.5em}
\end{figure}

We observe that DiffBIR and RestorerID obtain higher MANIQA scores primarily due to the quality gap between image- and video-based training data: existing image datasets are typically of higher quality than video datasets, a phenomenon also reported in~\cite{AnimateAnyone}. However, despite producing higher-quality individual frames, these Ref-FIR methods often suffer from severe temporal jitter when applied to videos, as illustrated in Fig.~\ref{fig:temporal_flicker}.
In contrast, our method attains significantly higher MANIQA than all other FVR methods while maintaining strong temporal consistency. Figure~\ref{fig:comp_sota} presents qualitative results on two synthetic examples from MovieID-Test. RestoreAnyone generates reconstructions that are visually closest to the ground truth, recovering fine-grained facial details (e.g., skin texture, contours, and local high-frequency cues) while preserving an identity-consistent facial structure.

Tab.~\ref{tab:comp_movieid_real} presents the real-world performance on MovieID-Real. While DiffBIR and RestorerID achieve higher perceptual quality on the synthetic benchmark, this advantage does not transfer to real-world videos. In contrast, our method maintains strong performance in both visual quality and identity consistency on MovieID-Real, demonstrating substantially better robustness and generalization under real data distributions. As shown in Fig.~\ref{fig:comp_real}, RestoreAnyone remains robust on real-world cases, restoring high-frequency details and preserving identity more reliably than competing methods. Since MovieID-Real contains identities unseen during training, its strong performance on this set further demonstrates the model’s zero-shot identity adaptation capability.

\begin{table}[t]
    \scriptsize
    \centering
    \setlength\tabcolsep{5pt}
    \caption{Investigation of reference conditioning mechanism. Weight-shared token/temporal  concatenation outperform other alternatives.
    }
    \vspace{-0.8em}
    \begin{tabular}{cccccc} 
\toprule
          & \textbf{LPIPS↓}          & \textbf{MANIQA↑}         & \textbf{IDS↑}            & $\phi$(\textbf{IDS})↑ & \textbf{FVD↓}             \\ 
\midrule
decoupled cross attention~\cite{FaceMe,RestorerID} & 0.343~                  & \textcolor{blue}{0.428~} & 0.749~                   & 68.9~                             & 115.5~                   \\
reference attention~\cite{DreamActor-H1}      & 0.347~                  & \textcolor{red}{0.431~}  & 0.757~                   & 71.1~                             & \textcolor{blue}{96.2~}  \\
KV cache~\cite{RefLDM}             & 0.335                   & 0.364~                   & 0.791~                   & 79.2~                             & 106.0                    \\
token concatenation           & \textcolor{blue}{0.329} & 0.391                    & \textcolor{blue}{0.797~} & \textcolor{blue}{82.1~}           & 108.1~                   \\
temporal concatenation        & \textcolor{red}{0.322}  & 0.421~                   & \textcolor{red}{0.855~}  & \textcolor{red}{97.8~}            & \textcolor{red}{96.1~}   \\
\bottomrule
\end{tabular}
    \label{tab:investigation}
    \vspace{-0.5em}
\end{table}

\vspace{-0.8em}
\subsection{Investigation of Reference Conditioning Mechanism}
To validate the proposed temporal concatenation for reference conditioning, we compare with widely used reference-integration designs including decoupled cross-attention~\cite{IPAdapter,FaceMe,CompositeContext,RestorerID,IP-FVR}, reference attention~\cite{DreamActor-H1}, KV-cache injection~\cite{RefLDM}. We also compare with a new variant as token concatenation, in which reference tokens and low-quality video tokens are concatenated after tokenization instead of in the VAE latent space.
Tab.~\ref{tab:investigation} shows quantitative results. Across metrics, temporal concatenation achieves the most balanced and strongest overall performance, delivering the best scores on most metrics. Notably, token concatenation, which also embeds the reference and input features into a shared sequence and therefore benefits from weight sharing, achieves the second-best overall performance among the compared designs. This observation supports our motivation that unifying $c_{\text{ref}}$ and $c_{\text{lq}}$ within a single sequence and modeling them with shared parameters is particularly effective for reference integration. Building on this principle, temporal concatenation further strengthens the interaction between the two streams by mixing them along the temporal dimension, enabling a more powerful joint denoising process in a single forward pass.

We also found that temporal concatenation makes more effective use of reference information, delivers strong identity consistency without resorting to an explicit identity-loss objective. 
Otherwise a 32.5\% TFLOPs (3.14 $\to$ 4.16) extra optimization compute and a 106.8\% VRAM (16.43 GB $\to$ 33.98 GB) extra VRAM usage would be introduced. See detailed quantitative comparison in the supplementary material.

\begin{figure}[t]
  \centering
  \includegraphics[width=\linewidth]{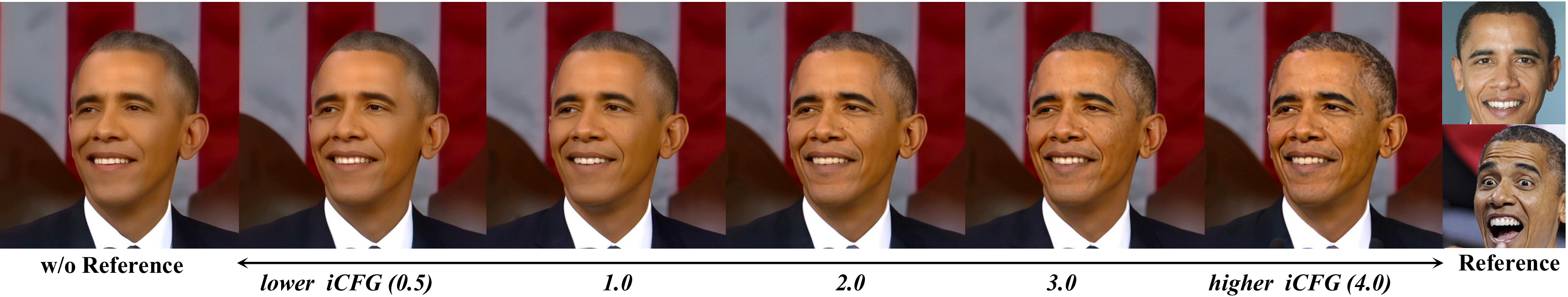}
  \vspace{-2em}
  \caption{Effect of image CFG (iCFG) strength $\lambda_2$. Moderate iCFG improves reference adherence, while excessive iCFG guidance may cause over-guidance.}
  \label{fig:effect_of_ref_CFG}
  \vspace{-0.5em}
\end{figure}

\subsection{Ablation Study}
\begin{figure}[t]
    \centering
    \begin{minipage}[t]{0.49\textwidth}
        \centering
        \begin{minipage}[t]{0.41\textwidth}
        \centering
        \includegraphics[width=\linewidth]{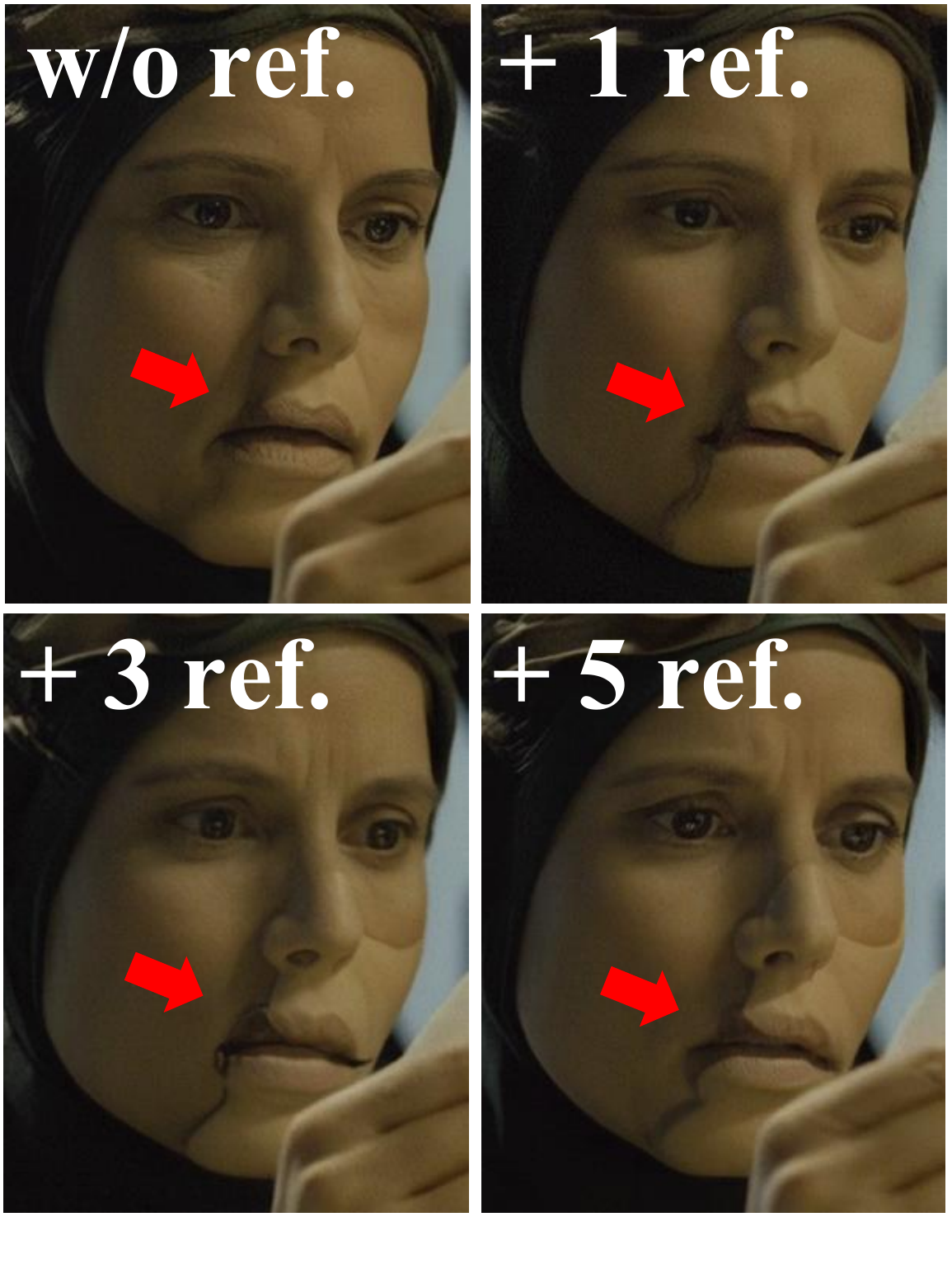}
        \label{subfig:effect_ref_num_a}
        \end{minipage}
        \begin{minipage}[t]{0.55\textwidth}
        \includegraphics[width=\linewidth]{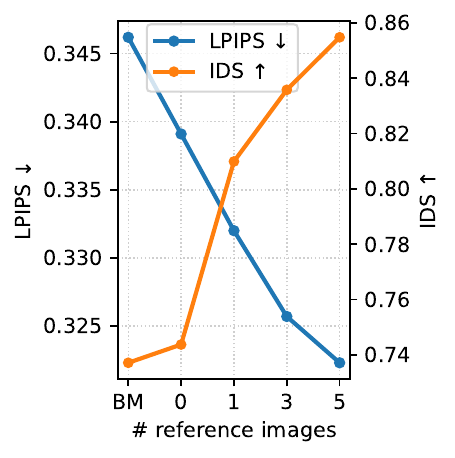}
        \label{subfig:effect_ref_num_b}
        \end{minipage}
        \vspace{-2em}
        \caption{Effectiveness of reference images and Sensitivity of reference Count.}\label{fig:effect_ref_num}
    \end{minipage}
    \hfill
    \begin{minipage}[t]{0.49\textwidth}
        \centering
        \begin{subfigure}[t]{0.485\linewidth}
            \centering
            \includegraphics[width=\linewidth]{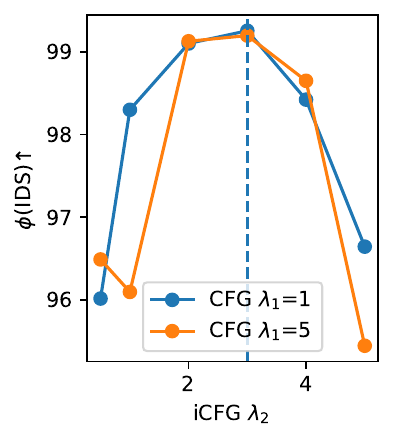}
        \end{subfigure}
        \hfill
        \begin{subfigure}[t]{0.495\linewidth}
            \centering
            \includegraphics[width=\linewidth]{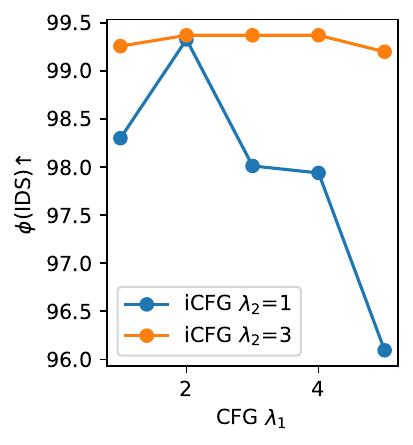}
        \end{subfigure}
        \vspace{-2em}
        \caption{Effect of CFG $\lambda_1$ and iCFG $\lambda_2$ on video identity consistency $\phi(\text{IDS})$.}
        \label{fig:cfg_icfg}
    \end{minipage}
    \vspace{-0.8em}
\end{figure}

\vspace{-0.5em}
\noindent{\textbf{Effectiveness of Reference Images and Count Sensitivity} }
Fig.~\ref{fig:effect_ref_num} verifies effectiveness of reference images: compared with BaseModel (BM) and the 0-reference setting, adding references improves both perceptual fidelity (LPIPS) and identity preservation (IDS).
Moreover, the method is sensitive to reference count. LPIPS decreases while IDS increases as the number of references grows from 1 to 5, with the most pronounced gains obtained using a small number of references (e.g., 0-1-3).

\begin{table}[t]
    \scriptsize
    \centering
    \setlength\tabcolsep{4pt}
    \caption{Necessity of using mask to label reference and video latents.}
    \vspace{-1em}
    \begin{tabular}{cccccccc} 
\toprule
                 & \textbf{PSNR↑} & \textbf{SSIM↑} & \textbf{LPIPS↓} & \textbf{MANIQA↑} & \textbf{IDS↑} & $\phi$(\textbf{IDS})↑ & \textbf{FVD↓}  \\ 
\hline
{3D-RoPE} & 30.519~        & 0.8158~        & 0.332~          & 0.436~           & 0.825~        & 92.7~                             & 114.7~        \\
{Fixed-$K$} & 30.343~        & 0.8175~        & 0.326~          & 0.407~           & 0.853~        & 96.3~                             & 107.6~        \\
{Mask}    & 30.770~        & 0.8180~        & 0.322~          & 0.421~           & 0.855~        & 97.8~                             & 96.1~         \\
\bottomrule
\end{tabular}
    \label{tab:necessity_of_mask}
    \vspace{-2em}
\end{table} 

\begin{table}[th]
    \scriptsize
    \vspace{-1em}
    \centering
    \setlength\tabcolsep{4pt}
    \caption{Necessity of the proposed UTAG module and MovieID-Train.}
    \vspace{-0.8em}
    \begin{tabular}{cccccccc} 
\toprule
 & \textbf{PSNR↑} & \textbf{SSIM↑} & \textbf{LPIPS↓} & \textbf{MANIQA↑} & \textbf{IDS↑} & $\phi$(\textbf{IDS})↑ & \textbf{FVD↓}  \\ 
\hline
RestoreAnyone & {30.944~} & {0.821~} & {0.320~} & 0.434~           & {0.876~} & {99.1~}            & {83.7~} \\
w/o UTAG    & 30.770~        & 0.818~         & 0.322~          & 0.421~           & 0.855~        & 97.8~         & 96.1~         \\
\makecell{w/o MovieID-Train \\ (w/ VFHQ~\cite{VFHQ})}       & 29.788~        & 0.781~         & 0.366~          & 0.475~           & 0.806~        & 86.1~         & 128.3~        \\
\bottomrule
\end{tabular}

    \label{tab:necessity_of_movieid}
\end{table} 

\noindent{\textbf{Ablation on Mask-based Latent Labeling} } 
Tab.~\ref{tab:necessity_of_mask} compares different strategies for partitioning reference and video latents. 
Specifically, we contrast our proposed mask-guided labeling with two alternatives: (i) \textbf{3D-RoPE}, which applies a fixed RoPE along the temporal axis to reference images, and (ii) \textbf{Fixed-$K$}, which assigns a fixed number $K$ of reference images.
As shown in the table, mask-guided labeling improves most metrics, with particularly pronounced gains in identity preservation (IDS and $\phi_{\text{syn}}(\mathrm{IDS})$) and a substantial reduction in FVD.
These results verify that incorporating masks is crucial for achieving high-fidelity and temporally coherent FVR.

\noindent{\textbf{Effect of UTAG module and MovieID} }
Tab.~\ref{tab:necessity_of_movieid} reports an ablation study on two key factors of RestoreAnyone: the proposed UTAG module and the training data (MovieID-Train vs.\ VFHQ-Train).
When removing UTAG (w/o UTAG), the performance consistently drops across reconstruction quality, identity preservation, and temporal coherence, indicating that UTAG is crucial for stable reference-conditioned restoration.
We further examine the effect of training data by replacing MovieID-Train with VFHQ-Train, where we sample reference frames from the non-input portion of the same clip to avoid overlap with the low-quality input segment.
While such in-video reference--target pairing still benefits identity consistency compared with generic settings, it remains clearly inferior to MovieID-Train, with substantially lower IDS and $\phi_{.3}(\mathrm{IDS})$ and much worse FVD.
Overall, these results validate the necessity of UTAG and demonstrate that MovieID provides more informative and diverse reference supervision, enabling more effective exploitation of reference images for high-fidelity and temporally coherent Ref-FVR.

\begin{figure}[t]
    \centering
    \includegraphics[width=\linewidth]{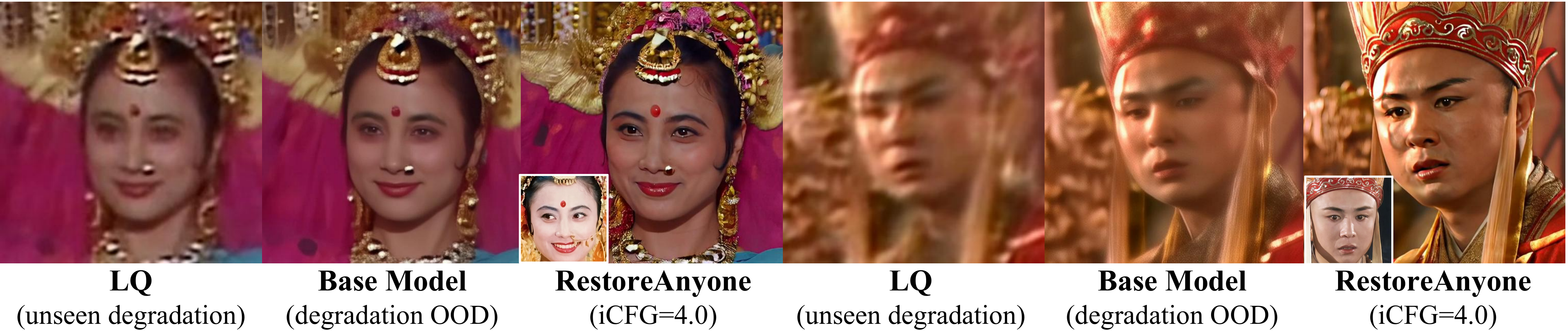}
    \vspace{-1.5em}
    \caption{iCFG-enabled generalization to Out-Of-Distribution (OOD) degradations, using data from the real vintage film \textit{Journey to the West} (1986). Although both models are trained under the same degradation setting, the base model fails on severely degraded inputs with unseen degradations, whereas RestoreAnyone delivers high-quality results with strong identity consistency, substantially broadening its applicability.}
    \label{fig:ood}
    \vspace{-0.5em}
\end{figure}

\noindent{\textbf{Effect of Image/Text CFG Scales }}
Fig.~\ref{fig:effect_of_ref_CFG} qualitatively shows that increasing the image-guidance strength (iCFG scale $\lambda_2$) improves visual fidelity and yields outputs that better adhere to the reference identity and appearance.
To further quantify this effect, Fig.~\ref{fig:cfg_icfg} plots the identity-consistency metric $\phi(\mathrm{IDS})$ under varying $\lambda_2$ and text CFG scale $\lambda_1$.
As shown in the left panel, $\phi(\mathrm{IDS})$ generally increases with $\lambda_2$ and peaks at a moderate value (around $\lambda_2\!\approx\!3$), while overly large $\lambda_2$ leads to a noticeable drop, suggesting an over-guidance effect.
The right panel further indicates that once iCFG is sufficiently strong (e.g., $\lambda_2=3$), $\phi(\mathrm{IDS})$ becomes less sensitive to text CFG scale $\lambda_1$, implying diminishing marginal benefits from text guidance when image-based guidance dominates.
Importantly, iCFG also help to improve robustness to out-of-distribution degradations: as illustrated in Fig.~\ref{fig:ood}, under real vintage-film degradations that are unseen during training, the base model fails with severe quality drop, whereas RestoreAnyone exihibits iCFG-enabled generalization with markedly higher-quality restorations and stronger identity consistency.

\vspace{-0.5em}
\subsection{Extensions}
\label{sec:extension}

\noindent{\textbf{Parameter-efficient adaptation.}}
Tab.~\ref{tab:ext_lora} shows that our method supports a seamless switch from full fine-tuning to LoRA-based adaptation.
A rank-64 LoRA trains only 87.5M parameters, corresponding to approximately 6.2\% of the full DiT, while retaining competitive reconstruction quality.
These results suggest that RestoreAnyone can be adapted in a parameter-efficient and modular manner, making it practical for resource-constrained deployment scenarios.

\begin{figure}[t]
    \centering
    \includegraphics[width=1\linewidth]{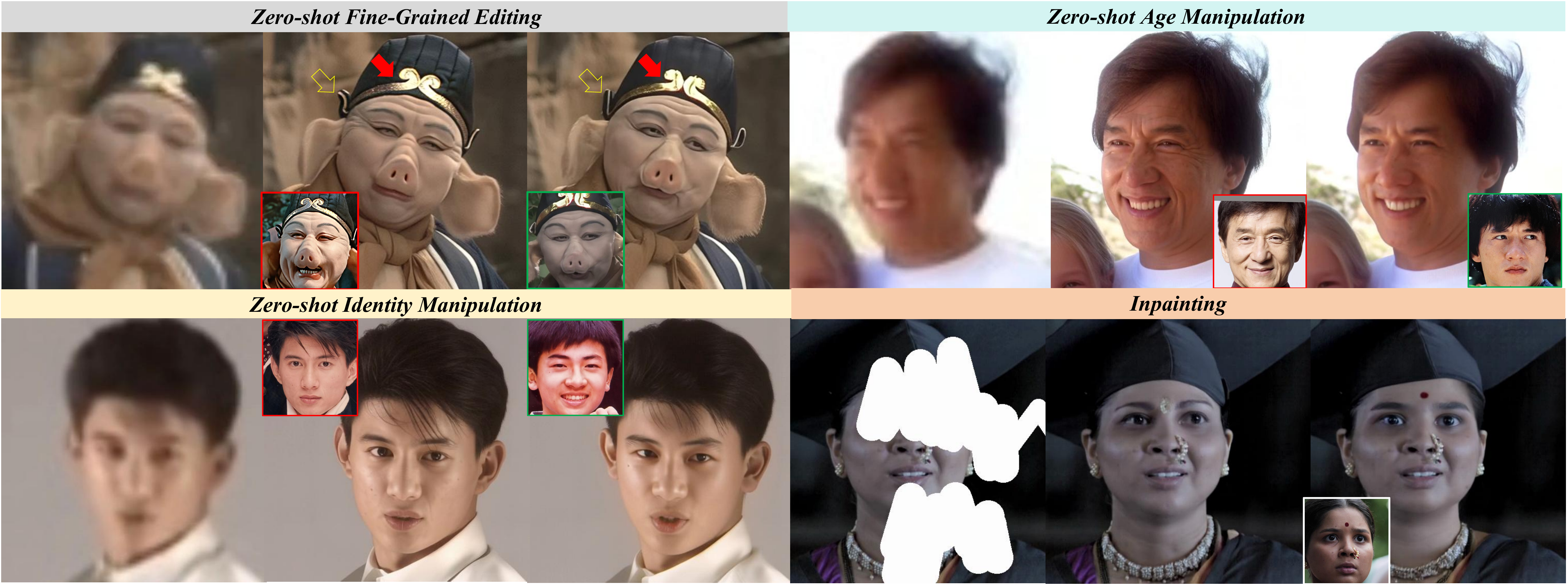}
    \vspace{-1.5em}
    \caption{Extended applications of RestoreAnyone. By simply adjusting textual and reference-image guidance, our method naturally supports \emph{training-free} face video manipulation, including zero-shot fine-grained editing, age and identity manipulation. With task-specific fine-tuning, it further extends to reference-guided video inpainting.} 
  \label{fig:more_editing}
  \vspace{-1em}
\end{figure}

\begin{table}[t]
    \scriptsize
    \vspace{-0.5em}
    \centering
    \setlength\tabcolsep{2pt}
    \caption{Parameter-efficient adaptation via LoRA (rank=64).}
    \vspace{-0.8em}
    \begin{tabular}{cccccccc} 
\toprule
                                                           & \textbf{PSNR↑} & \textbf{SSIM↑} & \textbf{LPIPS↓} & \textbf{MANIQA↑} & \textbf{IDS↑} & $\phi$(\textbf{IDS})↑ & \textbf{FVD↓}  \\ 
\hline
Full-tune                                                  & 30.659~        & 0.815~         & 0.325~          & 0.435~           & 0.855~        & 95.5~         & 89.9~         \\
w/ LoRA & 30.470~        & 0.809~         & 0.331~          & 0.436~           & 0.832~        & 93.1~         & 117.2~        \\
\bottomrule
\end{tabular}
    \label{tab:ext_lora}
    \vspace{-2em}
\end{table} 


\noindent{\textbf{Face Video Manipulation and Editing }}
Fig.~\ref{fig:more_editing} demonstrates that RestoreAnyone naturally extends to a range of face video manipulation tasks.
Specifically, by adjusting the textual and reference-image guidance, the model supports \emph{zero-shot} applications including fine-grained attribute editing, age manipulation, and identity manipulation, without task-specific training.
In addition, with task-specific training, our framework readily extends to a broader set of reference-guided face video editing tasks (e.g. inpainting).

\vspace{-0.5em}
\section{Conclusion}
In this work, we present RestoreAnyone, a reference-guided face video restoration framework that achieves high-quality and identity-consistent results based on effective reference conditioning mechanisms.
Concretely, we introduce weight-shared temporal concatenation and uncertainty-aware token-wise attention gating to better integrate reference cues while avoiding computationally expensive identity-loss supervision.
To support this underexplored Ref-FVR setting and fill data gap, we build MovieID, a large-scale benchmark with diverse identities and real-world variations.
Extensive experiments show substantial gains over prior methods, and further demonstrate that RestoreAnyone can serve as a face-specialized plug-in to mitigate critical facial failure cases in general video restoration pipelines.
Overall, RestoreAnyone pushes face video restoration toward a practical and dependable paradigm, and opens up a scalable route to face-aware enhancement for general video restoration systems.

\section{Appendix}
\subsection{Motivation with Theoretical Analysis}
\subsubsection{Degradation-dependent identity ambiguity}
\begin{figure}[t]
    \centering
    \includegraphics[width=0.75\linewidth]{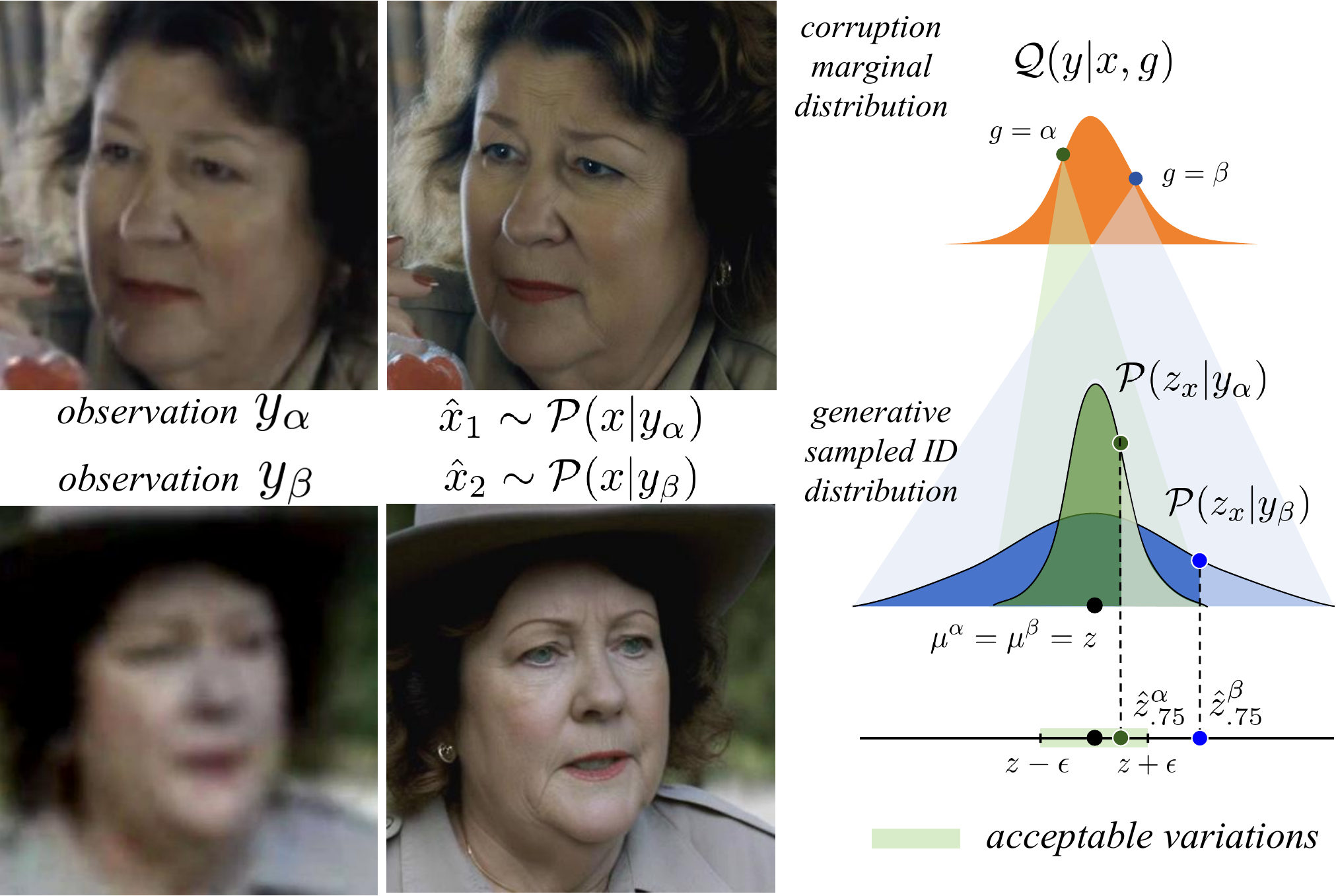}
\caption{Degradation-dependent identity ambiguity. Under a Gaussian approximation centered at the GT identity, severe degradation produces a broader projected ID distribution. While the 75th-percentile point under mild degradation remains within the acceptable variation interval, its severe-degradation counterpart can fall outside it.}
    \label{fig:supp_motivation}
    \vspace{-1pt}
\end{figure}

A generative restoration may appear visually plausible while deviating from the identity of the ground-truth (GT) face. Figure~\ref{fig:supp_motivation} illustrates this ambiguity using observations $y_\alpha$ and $y_\beta$ under mild and severe degradation, respectively. When degradation removes identity-relevant evidence, the observation provides weaker constraints on the restored identity. 

To formalize this uncertainty, we consider the conditional distribution of restored identity features given each degraded observation. Formally, let $x$ denote the GT image. We model the degradation process as $y_g\sim\mathcal{Q}(y\mid x,g)$, where $\mathcal{Q}$ is the conditional distribution of degraded observations given $x$ and a degradation setting $g$. The settings $g=\alpha$ and $g=\beta$ correspond to mild and severe degradation, respectively, as illustrated in the top row of Fig.~\ref{fig:supp_motivation}. Given an observation $y_g$, let $\hat{x}\sim\mathcal{P}(x\mid y_g)$ denote a restored sample, and $z_{\hat{x}}=\mathbf{v}^{\top}\mathcal{F}(\hat{x})$ its identity embedding projected onto a fixed unit direction $\mathbf{v}$. Here, $\mathcal{F}$ denotes the ArcFace identity feature extractor~\cite{ArcFace}. For this toy illustration, we approximate the induced one-dimensional distributions as
\begin{equation}
    z_{\hat{x}}\mid y_g\sim\mathcal{N}(z_x,\sigma_g^2),
    \qquad g\in\{\alpha,\beta\},\quad \sigma_\beta>\sigma_\alpha,
\end{equation}
where $z_x=\mathbf{v}^{\top}\mathcal{F}(x)$ is the projected GT identity. 

To illustrate how this difference in variance affects identity fidelity, we compare points at the same percentile in the two distributions. As shown in Fig.~\ref{fig:supp_motivation}, the 75th-percentile point under mild degradation remains within the illustrated acceptable variation range $[z_x-\epsilon,z_x+\epsilon]$, whereas its severe-degradation counterpart lies farther away and falls outside. This ambiguity motivates introducing reference images to provide additional identity cues, constraining plausible restorations toward the target identity.

\subsubsection{Vulnerability of fine-grained details}
Beyond introducing reference images, an important question is what information their representations should preserve. Highly abstract semantic features, such as identity embeddings, may capture who a person is while omitting fine-grained appearance details needed for faithful restoration. 

We use a Fourier-curve toy experiment to examine how corruption affects content of different complexities, providing an intuition for why fine-grained details are difficult to recover from degraded inputs alone. This experiment concerns signal distortion and does not directly estimate the identity distributions above.

For illustration, let $f(l,h)$ denote a Fourier curve parameterized by its low- and high-frequency components. We vary these components to construct a sequence $\mathcal{F}=\{f_1,\ldots,f_k\}$ with increasing content complexity. Each curve is corrupted using Gaussian blur and additive Gaussian noise. We denote the blur-kernel size by $b$ and the noise variance by $\eta$, and increase both across corruption settings $\{(b_1,\eta_1),\ldots,(b_p,\eta_p)\}$ to obtain the corrupted sets $\{\mathcal{F}'_1,\ldots,\mathcal{F}'_p\}$. We calculate PSNR between each original curve and its corrupted counterpart as a proxy for degradation-induced distortion; lower PSNR indicates greater distortion, rather than a direct measurement of information-theoretic loss.

\begin{figure}[h]
    \centering
    \includegraphics[width=0.5\linewidth]{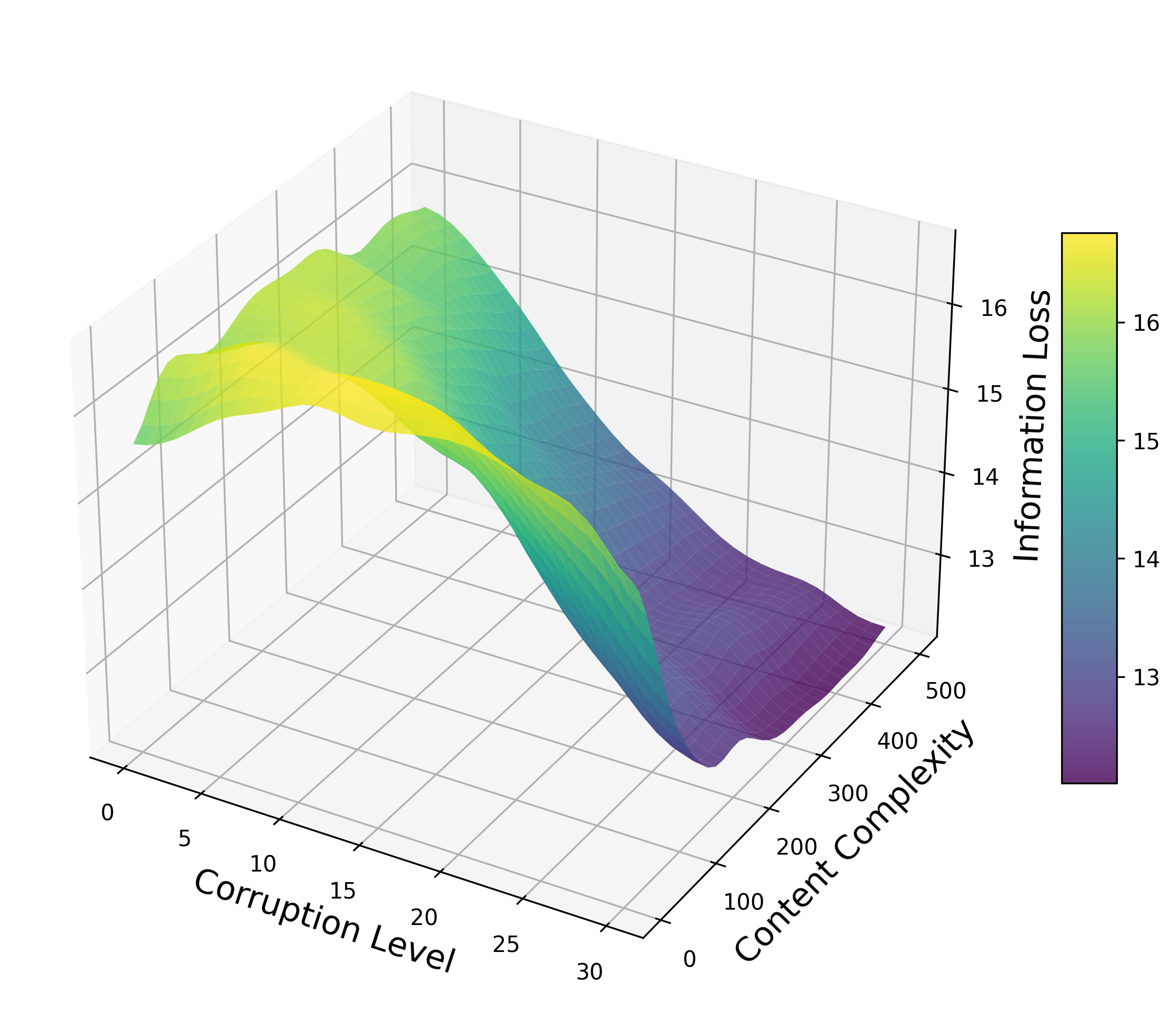}
    \caption{Fourier-curve toy experiment illustrating the joint effects of content complexity and corruption level. PSNR between original and corrupted curves serves as a proxy for signal distortion. The surface illustrates the vulnerability of complex content to corruption, motivating additional guidance for restoring fine-grained details.}
    \label{fig:info_loss_curve3d}
    \vspace{-1pt}
\end{figure}

Figure~\ref{fig:info_loss_curve3d} visualizes this proxy across corruption levels and content complexities. The toy experiment illustrates that the effect of corruption depends on both factors: increasingly complex content can suffer substantial distortion as corruption increases. This supports the intuition that retaining coarse structure does not ensure the preservation of fine-grained details.

Together, these illustrations not only motivate supplementing degraded inputs with identity-relevant evidence from high-quality reference images, but also an effective mechanism for preserving fine-grained appearance cues to enable broader applications.

\subsubsection{Relax the Face Alignment Assumption}
A prior work~\cite{VFRxBenchmark} analyzed the limitation of current methods, including the inherent flaw of the face alignment assumption. Recent work has tried to relax this assumption, among which PGTFormer~\cite{PGTFormer} attempted to replace the alignment with the facial parsemap as a new positional prior, and SVFR~\cite{SVFR} directly leveraged video diffusion prior to cover the facial object space. In designing our method, we also relax the face-alignment assumption and adopt two main strategies to mitigate the negative effects introduced by this relaxation. We explain these two strategies from the perspective of the advantages that alignment typically provides:
\begin{enumerate}
    \item The first advantage that an alignment operation provides is the positional prior. In our experiments, we find that a powerful generative prior can handle this task without any geometric prior.
    \item The second advantage given by the alignment is the increased semantic resolution. By enlarging the object so that it fills the central region of the frame, it is no longer a small object in the scene but a high-resolution semantic target. In our method, we also assume that the facial object roughly fills the frame. Data that do not satisfy this assumption are excluded from the training set. 
\end{enumerate}


\subsection{More Implementation Details}\label{sec:imp_details}

\begin{table}[t]
    \small
    \centering
    \setlength\tabcolsep{1pt}
    \caption{To better achieve a FVR Base Model, we compare Adapter-training~\cite{VACE} versus Full-tuning~\cite{SimpleGVR} on MovieID-Test. }\label{tab:control_fulltune}
    \begin{tabular}{cccccc} 
\cmidrule[\heavyrulewidth]{1-1}\cmidrule[\heavyrulewidth]{2-6}
                 & \textbf{PSNR}↑ & \textbf{SSIM↑} & \textbf{LPIPS↓} & \textbf{MANIQA↑} & \textbf{FVD↓}  \\ 
\midrule
Adapter-tuning & 30.664        & 0.8131         & 0.362          & 0.394           & 139.1        \\
Full-tuning      & 29.966        & 0.8033         & 0.346          & 0.432           & 131.5        \\
\bottomrule
\end{tabular}
\end{table} 

\begin{figure}[t]
  \centering
  \includegraphics[width=0.6\linewidth]{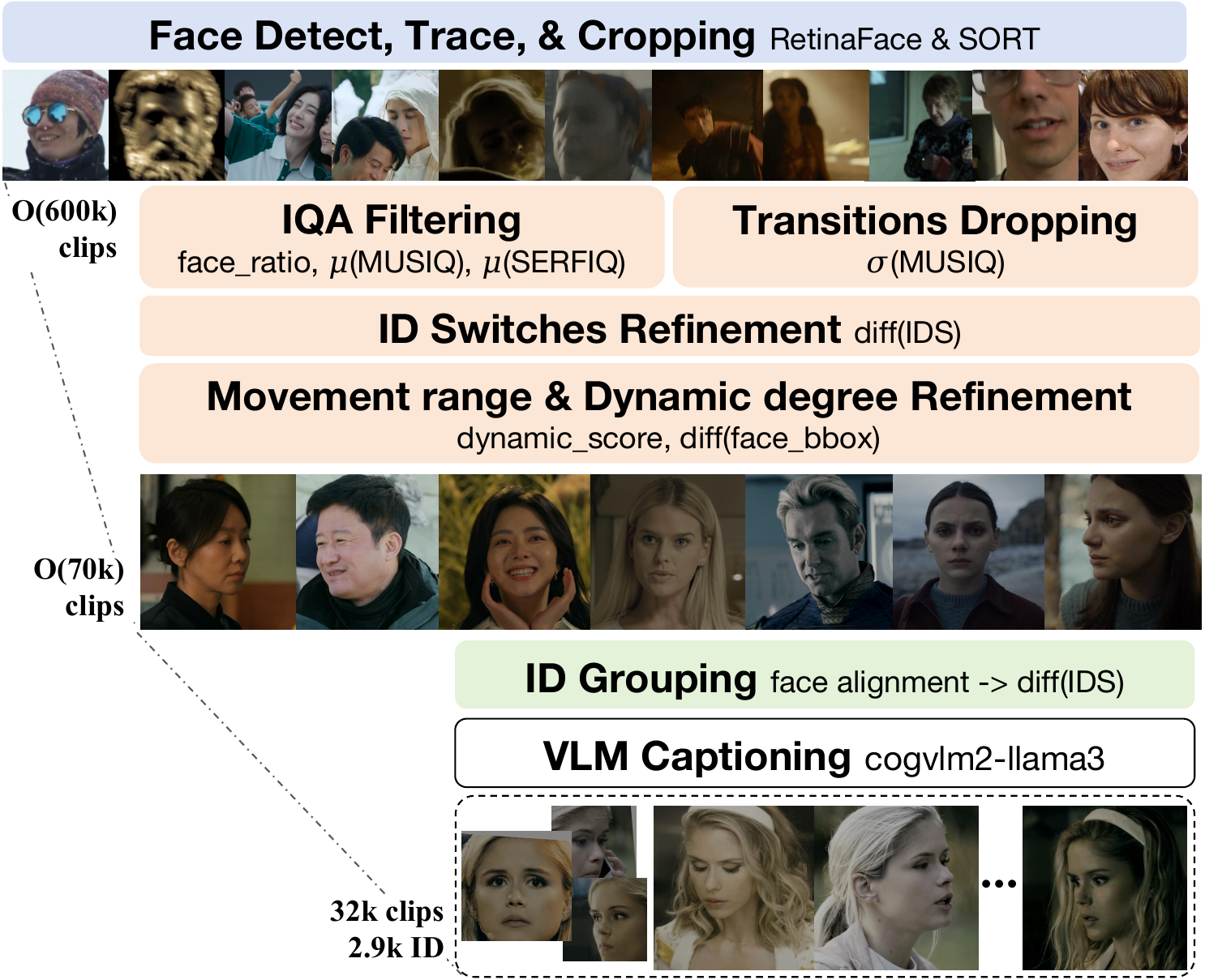}
  \caption{Data curation pipeline for MovieID benchmark. The resulting MovieID-Train comprises 32k video clips spanning 2.5k distinct identities, with each identity captured in diverse scenes.}
  \label{fig:data_pipe}
\end{figure}

\begin{figure*}[]
    \centering
    \includegraphics[width=1\linewidth]{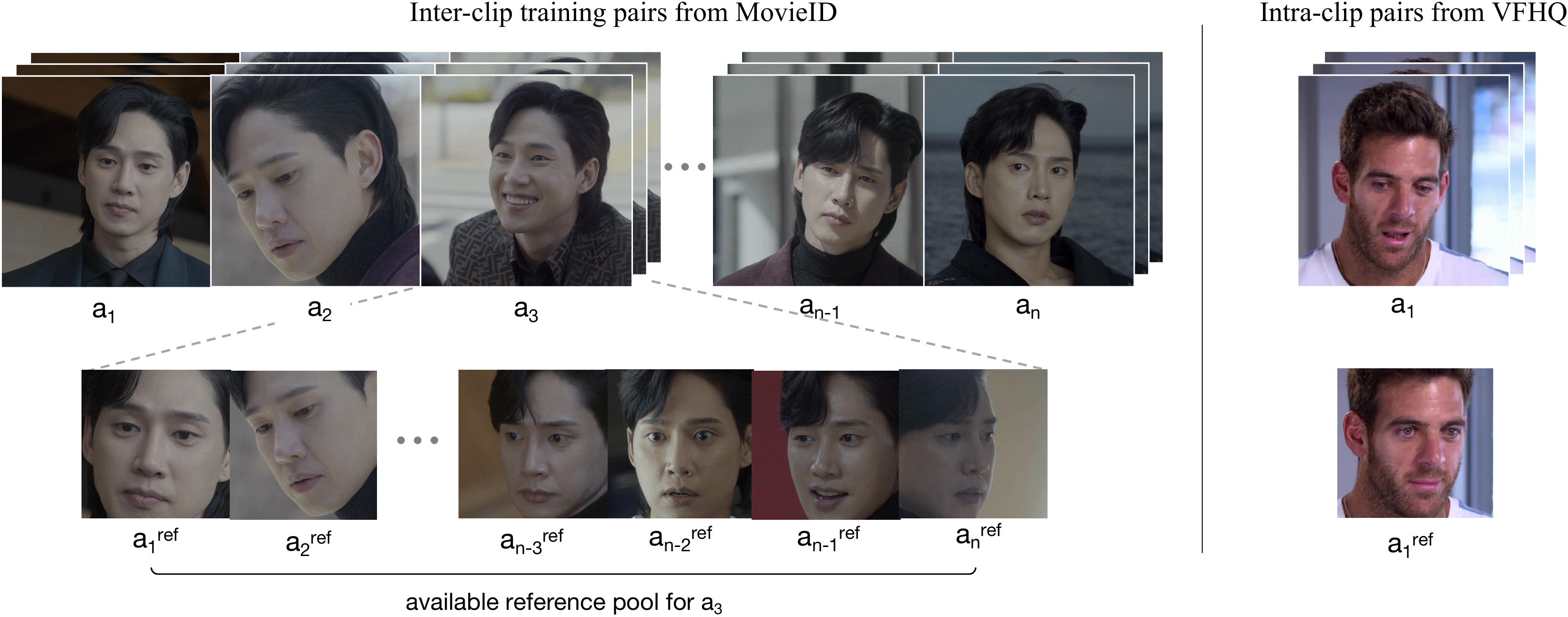}
    \caption{Differences in training-pair construction between MovieID and an existing dataset, VFHQ~\cite{VFHQ}. While MovieID generates more diverse training pairs by using cross-scene reference images, VFHQ can only derive reference images from training video. } 
  \label{fig:data_visual}
\end{figure*}

\begin{table}[t]
    \scriptsize
    \centering
    \setlength\tabcolsep{1.5pt}
    \caption{Quantitative comparison of state-of-the-art methods on the public VFHQ-Test (w/o reference) dataset. RestoreAnyone achieves state-of-the-art overall performance in no-reference FVR task. }
    \vspace{-0.5em}
    \begin{tabular}{ccccccccc} 
\toprule
    & \textbf{Method}      & \textbf{PSNR↑}   & \textbf{SSIM↑}  & \textbf{LPIPS↓} & \textbf{MANIQA↑} & \textbf{IDS↑}   & $\phi$(\textbf{IDS})↑  & \textbf{FVD↓}    \\
\midrule
\multirow{3}{*}{FIR} & CodeFormer~
\cite{CodeFormer} & 26.3882          & 0.7771          & 0.3506          & 0.4443           & 0.752~          & 74.34~          & 179.412~         \\
    & DiffBIR~\cite{DiffBIR}              & 25.6539          & 0.7272          & 0.4029          & \textcolor{red}{0.510}  & 0.792~          & 82.2~          & 175.1~         \\
    & PGDiff~\cite{PGDiff}               & 25.7279          & 0.768           & 0.3955          & 0.371           & 0.596~          & 19.6~          & 231.8~         \\
\midrule
\multirow{4}{*}{FVR} & PGTFormer~\cite{PGTFormer}            & \textcolor{blue}{26.7602}  & \textcolor{red}{0.7956} & \textcolor{red}{0.2848} & 0.406           & \textcolor{red}{0.849}~ & \textcolor{blue}{96.9~}  & 114.9~         \\
    & KEEP~\cite{KEEP}                 & 26.5482          & 0.7835          & 0.3608          & 0.378           & 0.789~          & 87.9~          & 180.9~         \\
    & SVFR~\cite{SVFR}                 & 24.5476          & 0.7447          & 0.3190           & 0.418           & 0.796~          & 85.0~          & \textcolor{red}{86.0}~ \\
    & RestoreAnyone~(ours) & \textcolor{red}{26.9483} & \textcolor{blue}{0.7945}  & \textcolor{blue}{0.2851}  & \textcolor{blue}{0.473}   & \textcolor{blue}{0.840~}  & \textcolor{red}{97.7~} & \textcolor{blue}{99.5~}  
  \\
\bottomrule
\end{tabular}
    \label{tab:vfhq}
\end{table}

\noindent{\textbf{Effect of identity-loss supervision.}}
Compared with the no-ID-loss baseline, adding explicit identity-loss supervision increases training computation and memory usage. We found that adding explicit ID-loss supervision did not improve performance. We attribute this limited benefit to the entanglement between the degradation degree and the diffusion step $t$. Either heavier degradations from LQ videos or larger diffusion steps yield a larger ID loss value, resulting in noisy supervision signals.

\begin{table}[t]
    \small
    \centering
    \setlength\tabcolsep{1pt}
    \caption{Effect of text prompt $c_{\text{txt}}$ in the proposed RestoreAnyone. Without a descriptive text prompt (empty string), our proposed method shows a slightly degraded performance but demonstrate robust performance regarding identity consistency rate $\phi_{\xi}(\text{IDS})$. }
    \vspace{-0.5em}
    \begin{tabular}{ccccccc} 
\toprule
         & \textbf{SSIM↑} & \textbf{LPIPS↓} & \textbf{MANIQA↑} & \textbf{IDS↑} & $\phi$(\textbf{IDS})↑ & \textbf{FVD↓}  \\ 
\hline
w/ prompt  & 0.815~        & 0.325~         & 0.435~         & 0.855~       & 95.5~        & 89.9~       \\
w/o prompt & 0.804~        & 0.337~         & 0.435~         & 0.846~       & 95.8~        & 123.7~       \\
\bottomrule
\end{tabular}
    \vspace{-0.5em}
    \label{tab:effect_prompt}
\end{table} 

\begin{table}[t]
    \small
    \centering
    \setlength\tabcolsep{2pt}
    \caption{Effect of explicit identity-loss supervision on training cost and restoration performance on MovieID-Test.}
    \begin{tabular}{ccccccc} 
\toprule
                   & VRAM (GB)↓  & TFLOPs↓ & LPIPS↓  & MANIQA↑ & IDS↑    & $\phi$(\textbf{IDS})↑  \\ 
\hline
w/ ID loss         & 33.98     & 4.16   & 0.334 & 0.343 & 0.856 & 95.8   \\
w/o ID loss & 16.43     & 3.14   & 0.322 & 0.421 & 0.855 & 97.8    \\
\bottomrule
\end{tabular}
    \label{tab:ablation_id_loss}
\end{table}

\begin{figure*}[h]
    \centering
    \includegraphics[width=1\linewidth]{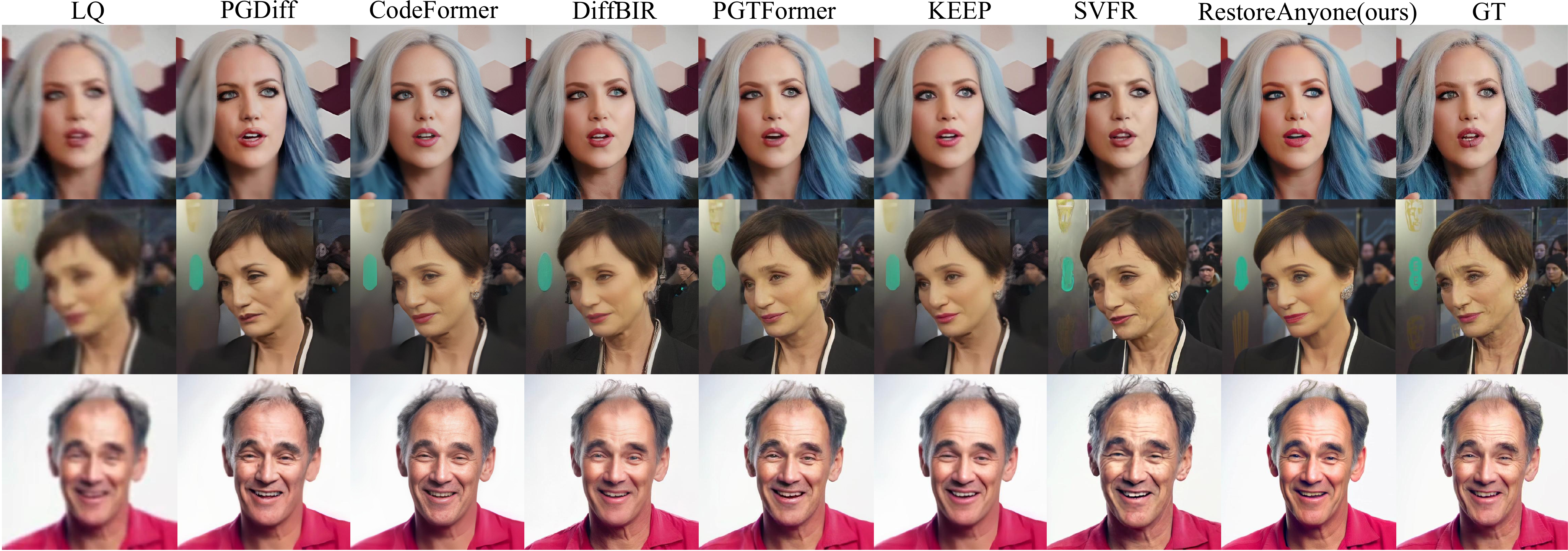}
    \caption{Performance comparison of RestoreAnyone and other state-of-the-art methods on the public VFHQ-Test dataset. Despite the absence of reference images in VFHQ-Test, RestoreAnyone still produces more visually pleasing and coherent results than existing methods. } 
  \label{fig:comp_vfhq}
\end{figure*}

\noindent{\textbf{FVR Base Model} } 
There are typically two approaches to achieve an FVR model based on a T2V foundation model: (1) \textbf{Adapter-tuning} the DiT using adapter modules while keeping the original backbone frozen; (2) \textbf{Full-tuning} the entire T2V model. To compare performances of these two implementations, we run experiments of adapter-tuning following VACE~\cite{VACE} (duplicate a parallel DiT branch) and full-tuning following SimpleGVR~\cite{SimpleGVR}. In both settings, the LQ latents is introduced by concatenating the latents with noise along the channel dimension. Their quantitative comparison is shown in Tab.~\ref{tab:control_fulltune}. Based on our experiments, we further find that: 
\begin{enumerate}
    \item Adapter-tuning is more prone to color deviations and yields suboptimal visual results. In addition, the size of the resulting model is usually 1 to 2 times the original model, depending on the number of DiT blocks added.
    \item Full-tuning with a small learning rate $5e-6$ yields superior results while ensuring sufficiently fast convergence with 15k training steps. Note that despite using full-tuning, the resource consumption is still in a reasonable range as reported in Sec.~\ref{sec:exp_details}.
\end{enumerate}
Given its better performance and resultant smaller model size, full-tuning is finally employed for the FVR Base Model and all other experiments in the main paper. 
However, as shown in Tab.~\ref{tab:control_fulltune}, the fully fine-tuned FVR Base Model demonstrates better generative capability with much higher MANIQA but suffers from degraded fidelity (lower SSIM) due to excessive erroneous details. This problem is significantly alleviated by our proposed reference-based FVR tuning. 

\noindent{\textbf{Vision Encoders} }
We elaborate on the implementation details of vision encoders $\mathcal{E}'$ for reference images. Formally, given the vision encoder $\mathcal{E}'$, the decoded reference features $c_\text{ref}$ are
\begin{equation}
    c_\text{ref}=\mathcal{E}'_\text{VAE}(x_\text{ref})\in \mathbb{R}^{K\times c\times h\times w},
\end{equation}
where $\mathcal{E}'$ is a 3D causal VAE encoder.
We rearrange the reference images to batch channel so that no temporal compression involved to encode individual images.
Also, $\mathcal{E}'$ can also be given as variants, such as a CLIP encoder and an ArcFace encoder, the decoded reference features are given as 
\begin{equation}
\begin{aligned}
    c_\text{ref}=\mathcal{E}'_\text{ArcFace}(x_\text{ref})&\in \mathbb{R}^{K\times c_1 \times h_1 \times w_1} \\
    &\to \mathbb{R}^{K\times (h_1+w_1) \times c_1},
    \\
    c_\text{ref}=\mathcal{E}'_\text{clip}(x_\text{ref})&\in \mathbb{R}^{K\times c_2 \times d_2}.
\end{aligned}
\end{equation}
We use hidden layer features before the pooling layer from both CLIP and Arcface Encoder to obtain less compressed features. The Arcface feature map $c\times h_1\times w_1=512\times7\times 7$ is reshaped as $49\times512$, while the CLIP vision embedding is $c_2\times d_2=256\times1280$.

\subsection{More Details of MovieID Benchmark}
\noindent{\textbf{Data Curation} }
The data sources of the curated MovieID are mainly publicly-available, high-quality movies, short movies, TV shows, documentaries, and video excerpts from short-video platforms. We firstly download the source media files from the internet and then process them using the following curation pipeline. We illustrate the data curation pipeline as Fig.~\ref{fig:data_pipe}.
For face data preprocessing, a common practice in the field of face image restoration (FIR) is to estimate the bounding box and landmarks of every face in the image, and then warp them into aligned faces~\cite{mtcnn} as model inputs~\cite{CodeFormer,GFPGAN,PGDiff,DiffBIR}. 
This alignment not only serves as an implicit position prior, but also filters out unnecessary background and expands the actual pixels of the face region. We follow this idea to process the face video clip to ensure only one identity dominates the clip, and then add a $30\%$ margin space as the final face clip.
Then, we use quantitative metrics to filter out low-quality clips as described in the main content.
Finally, all the resulting face clips are annotated using \textit{CogVLM2-Llama3-Caption}~\cite{CogVideoX}.

\noindent{\textbf{Reference Extraction} }
For an identity with $n$ clips as $a=\{a_1,a_2...,a_n\}$, we extract one frame of the highest quality from each clip as the reference list as $a^\text{ref}=\{a_1^\text{ref},a_2^\text{ref}...,a_n^\text{ref}\}$. When constructing reference-clip training pairs, we exclude pairs that are derived from the same video, i.e. $(a_k^\text{ref},a_k)$. This exclusion is designed to provide stronger regularization. While training on pairs like $(a_k^\text{ref},a_k)$ has been demonstrated feasible with effective methods employed, this regularization enables the model to achieve better performance in real-world settings.

\noindent{\textbf{Data Visualization} }
We visualize the differences in training-pair data construction between our MovieID and the public VFHQ in Fig.~\ref{fig:data_visual}. Since VFHQ lacks multiple clips per identity, the reference images can only be extracted from the same source video, i.e. only pairs like $(a^\text{ref},a)$ are available such that $a$ represent the only clip from a specific identity.

\begin{figure*}
    \centering
    \vspace{-1em}
    \includegraphics[width=1\linewidth]{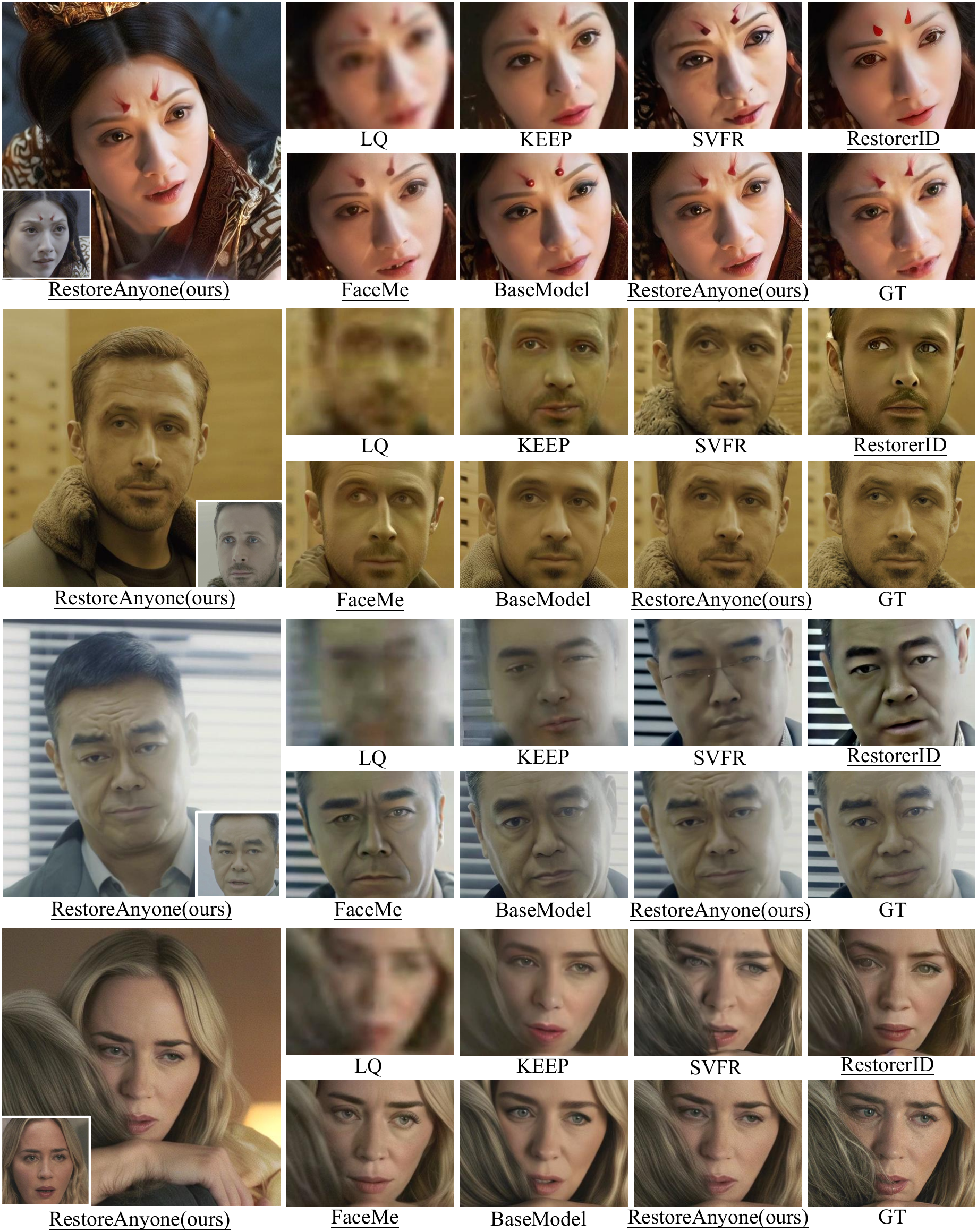}
    \vspace{-1em}
    \caption{More qualitative comparison on synthetic MovieID-Test. Numerous samples show that RestoreAnyone can preserve fine-grained details such as facial markings, beard textures, and eyebrow shapes. } 
  \label{fig:more_comp_syn}
\end{figure*}

\begin{figure}[]
    \centering
    \includegraphics[width=1\linewidth]{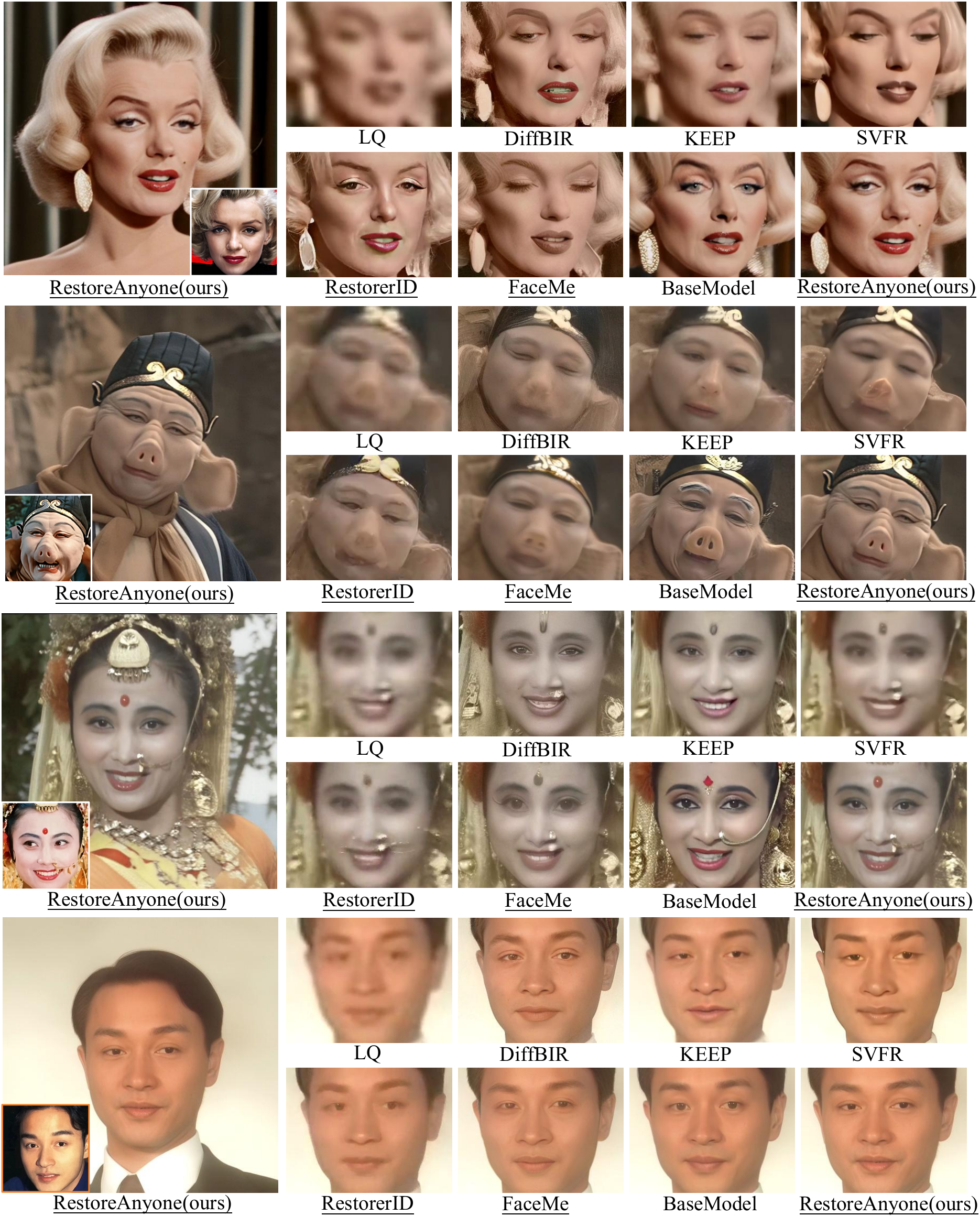}
    \vspace{-1.5em}
    \caption{More qualitative comparison on MovieID-Real. The second sample further shows RestoreAnyone’s ability to follow non-facial regions, with the golden hat patterns fully restored. } 
  \label{fig:more_comp_real}
\end{figure}

\begin{figure}[]
    \centering 
    \begin{subfigure}{\linewidth}
    \includegraphics[width=1\linewidth]{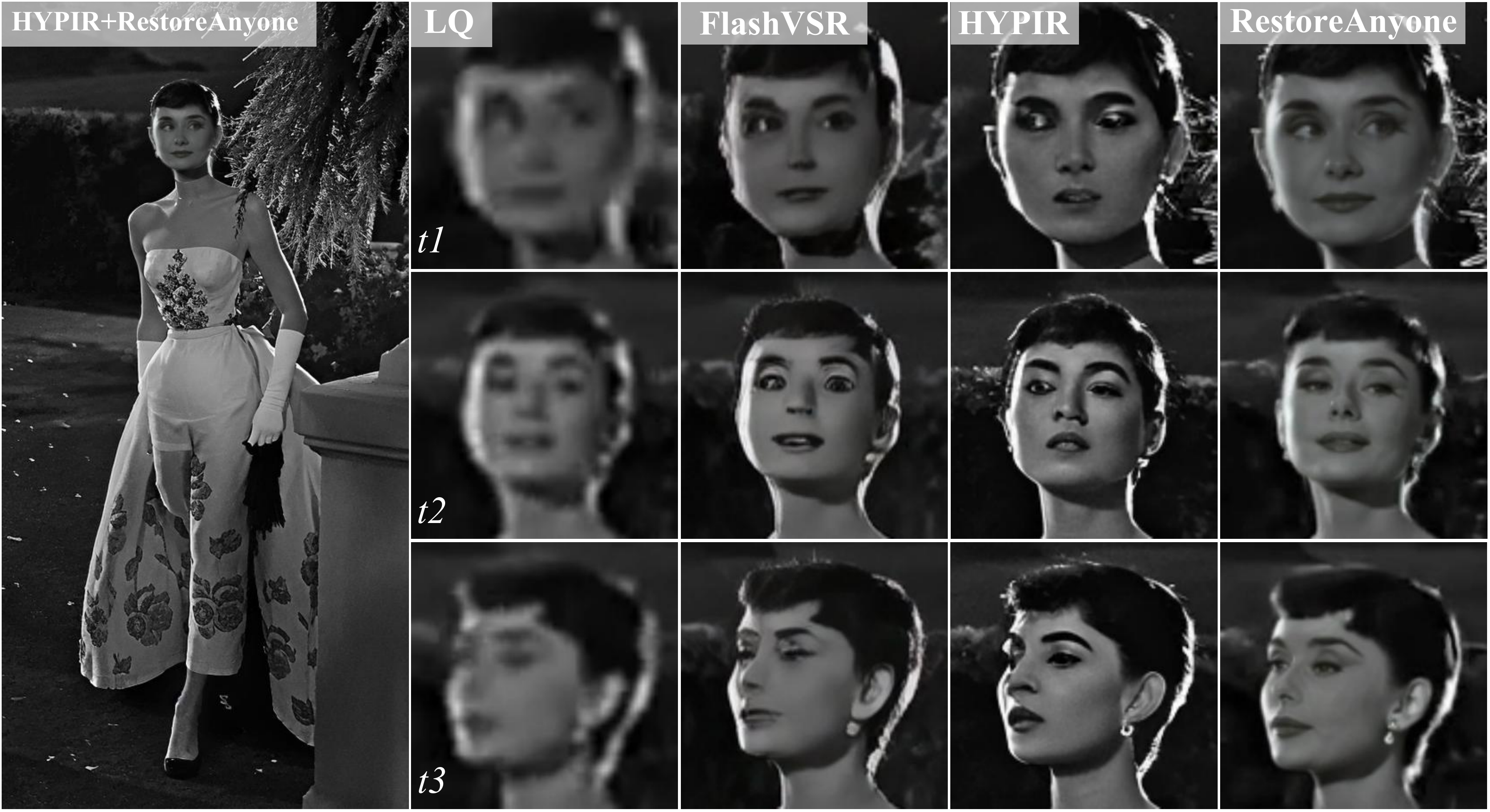}
    \end{subfigure}
    \caption{RestoreAnyone can serve as a plug-and-play face restoration module for general VR~\cite{flashvsr} and IR~\cite{hypir} models. }
  \label{fig:fix_general_b}
\end{figure}

\begin{figure}[]
    \centering 
    \begin{subfigure}{\linewidth}
    \includegraphics[width=1\linewidth]{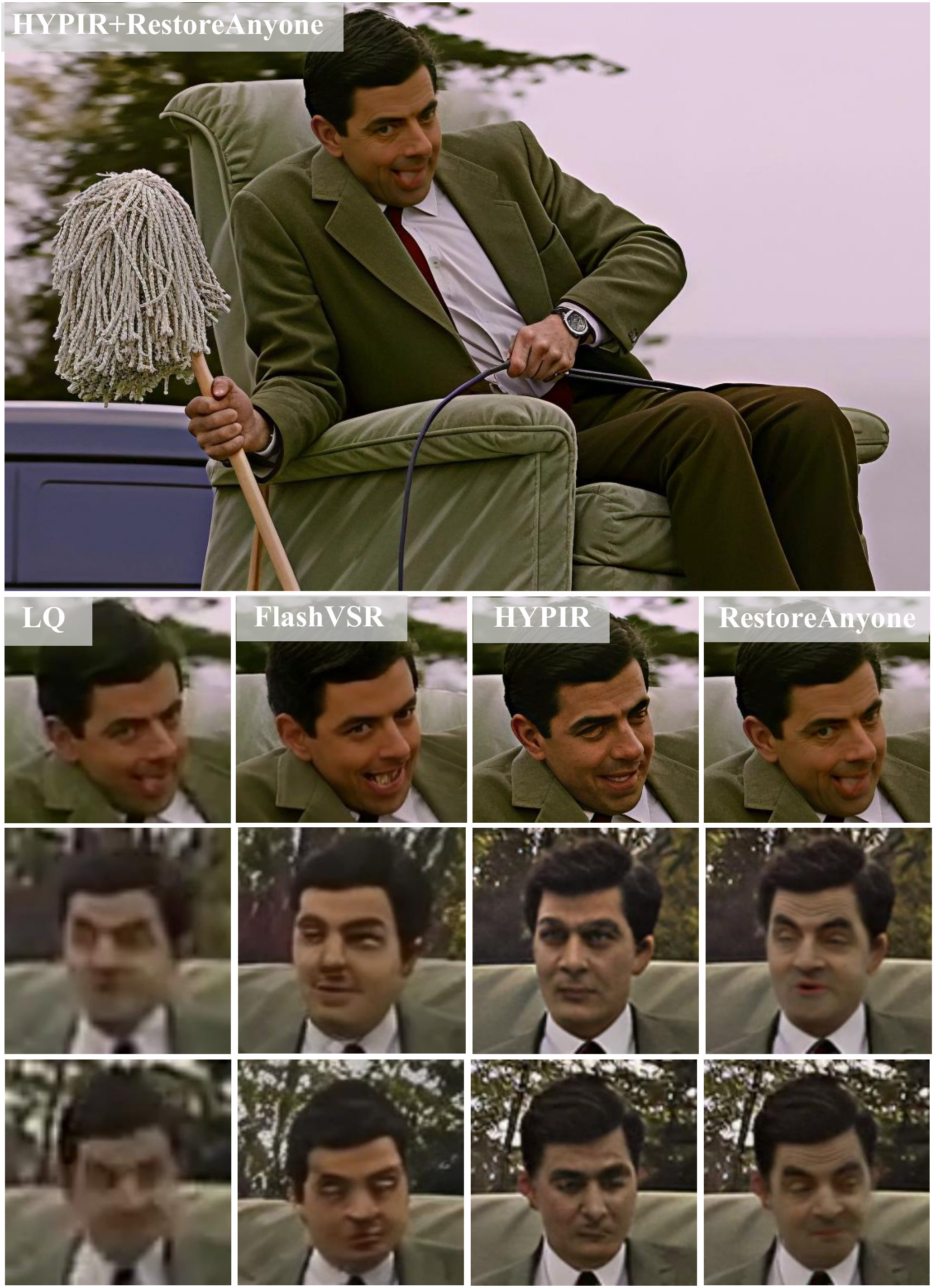}
    \end{subfigure}
    \caption{RestoreAnyone can serve as a plug-and-play face restoration module for general VR~\cite{flashvsr} and IR~\cite{hypir} models. }
  \label{fig:fix_general_c}
\end{figure}

\begin{figure}[]
    \centering
    \includegraphics[width=1\linewidth]{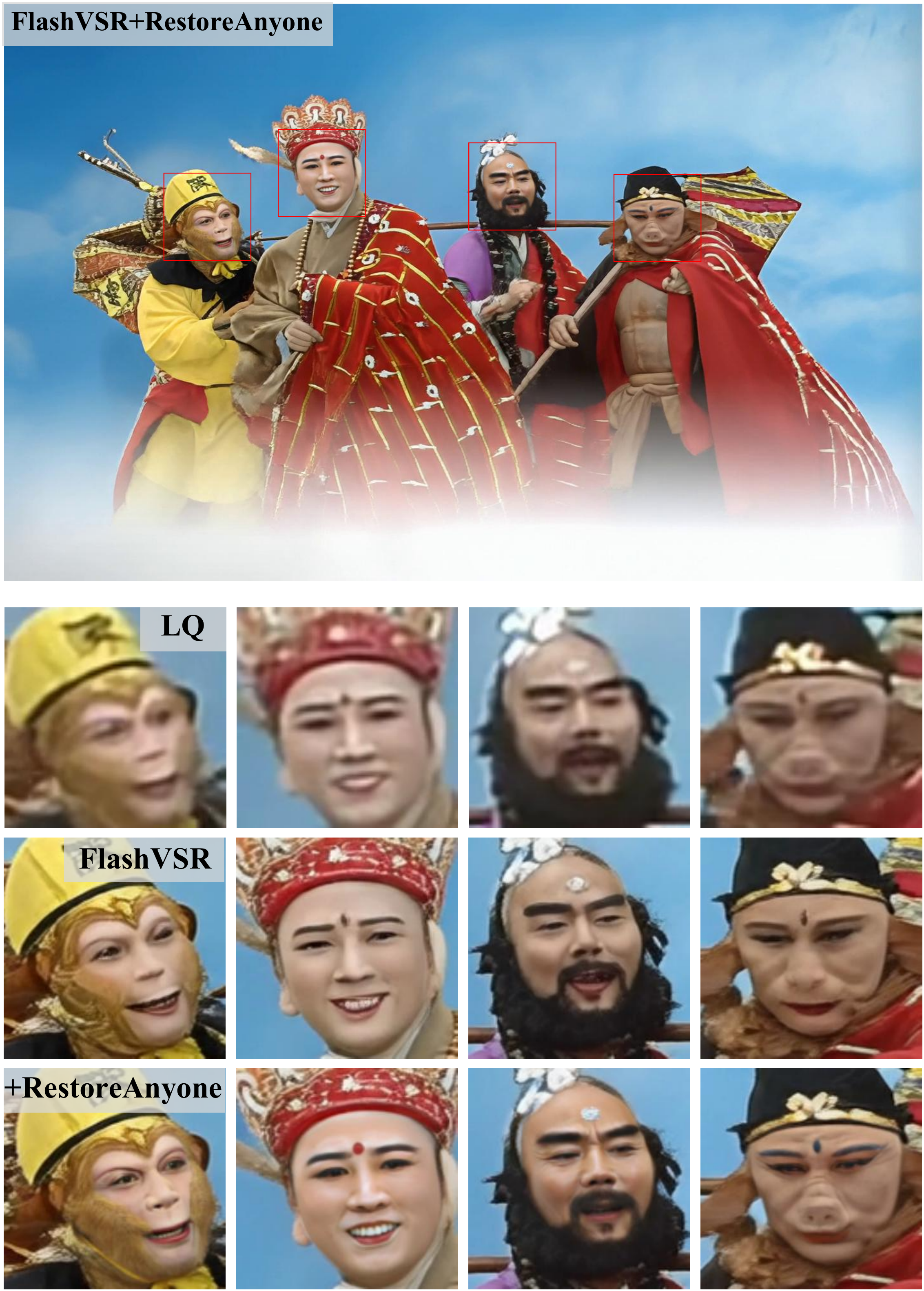}
    \vspace{-0.5em}
    \caption{RestoreAnyone can serve as a plug-and-play face restoration module for general VR ~\cite{flashvsr}.} 
  \label{fig:fix_general_a}
\end{figure}

\begin{figure}[]
    \centering
    \vspace{-0.7em}
    \includegraphics[width=\linewidth]{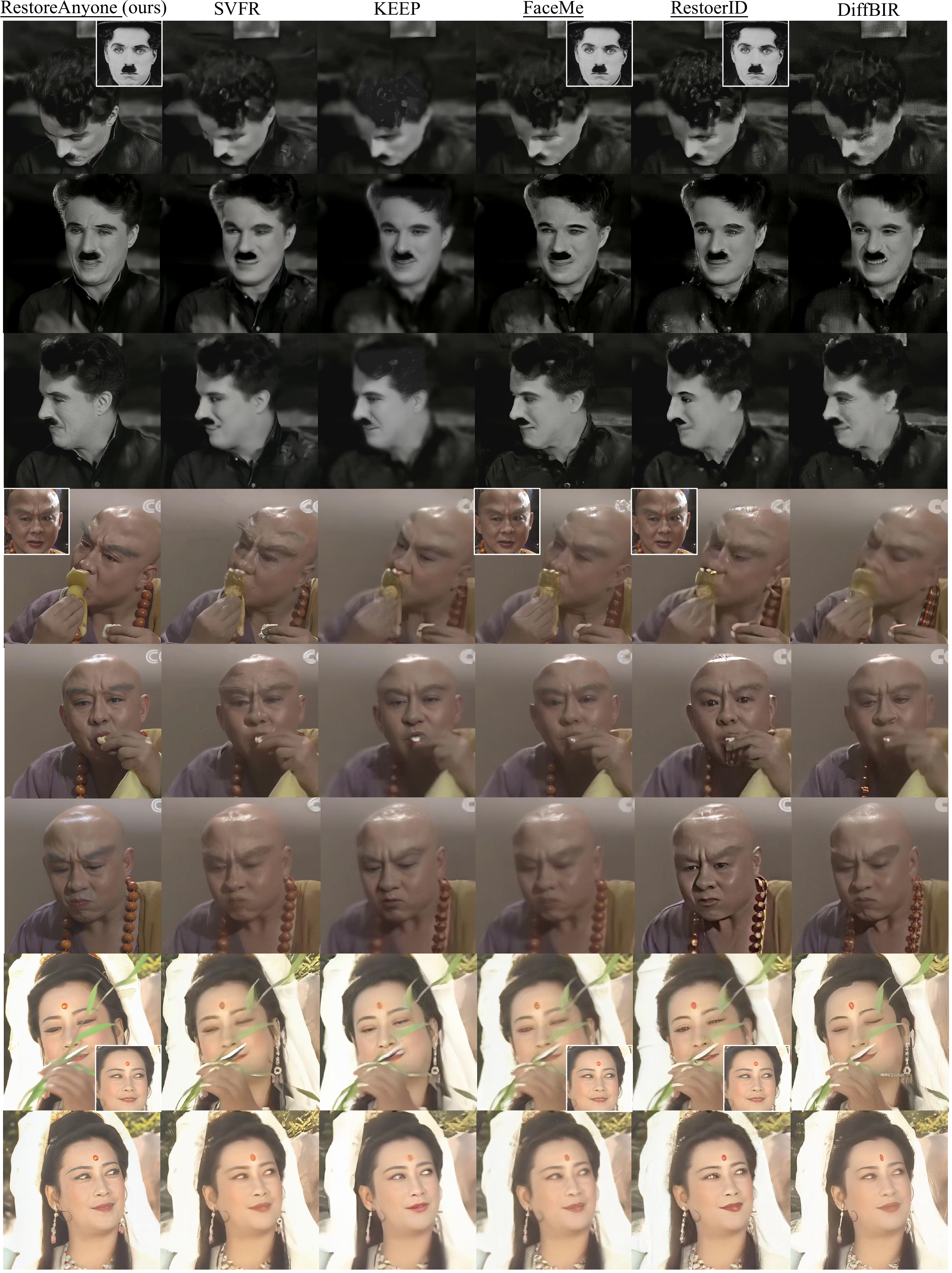}
    \vspace{-0.5em}
    \caption{Motion robustness validation of the proposed method on facial clips with various motions, which are hard to tackle for FIR methods. } 
  \label{fig:motion_robustness}
\end{figure}

\subsection{Experiment Details}\label{sec:exp_details}

\noindent{\textbf{Runtime and Memory Efficiency} }
Despite employing full-tuning, resource consumption remains within a reasonable range. We pre-cache text embeddings offline and offload the text encoder during training, reducing the VRAM required for full tuning Wan-1.3B~\cite{Wan2.1} to approximately 14 GB on an NVIDIA A6000 GPU. We use an input resolution of $512\times512\times17$, and batch sizes of 2 and 1 for BaseModel and all subsequent models, respectively.

\noindent{\textbf{Implementation of $\phi(\textbf{IDS})$} }
To measure video-level identity consistency, we define the identity consistency rate $\phi(\textbf{IDS})$ as the fraction of restored frames whose identity distance from the target is below a fixed threshold $\xi$. Given a restored video with $N$ frames $\hat{y}=\{\hat{y}_1,\hat{y}_2,\ldots,\hat{y}_N\}$, the corresponding target video or reference image $y$, and a facial feature descriptor $\mathcal{F}$, we compute
\begin{equation}
    \phi_{\xi}(\textbf{IDS}) = \frac{1}{N}\sum_{i=1}^{N} \mathbf{1}\!\left[1-\operatorname{CosSim}\!\left(\mathcal{F}(\hat{y}_i),\mathcal{F}(y_i)\right) \leq \xi\right],
\end{equation}
where $\mathbf{1}[\cdot]$ is the indicator function and $\xi$ is the maximum accepted identity distance. Here, $y_i$ denotes the corresponding target frame in the synthetic setting and the same reference image $y$ for every frame in the real-world setting. For the synthetic MovieID-Test set, each restored frame is compared with its corresponding ground-truth frame from the same clip. For synthetic datasets, we use $\xi=0.3$ where $\mathrm{IDS}$ is calculated between predicted videos and their ground-truth correspondences. For real-world test sets, we use $\xi=0.5$ where $\mathrm{IDS}$ is calculated between predicted videos and their reference images in the wild. Both thresholds are fixed before evaluation and applied uniformly to all methods and samples in this paper.

\begin{figure}[t]
    \centering
    \includegraphics[width=0.8\linewidth]{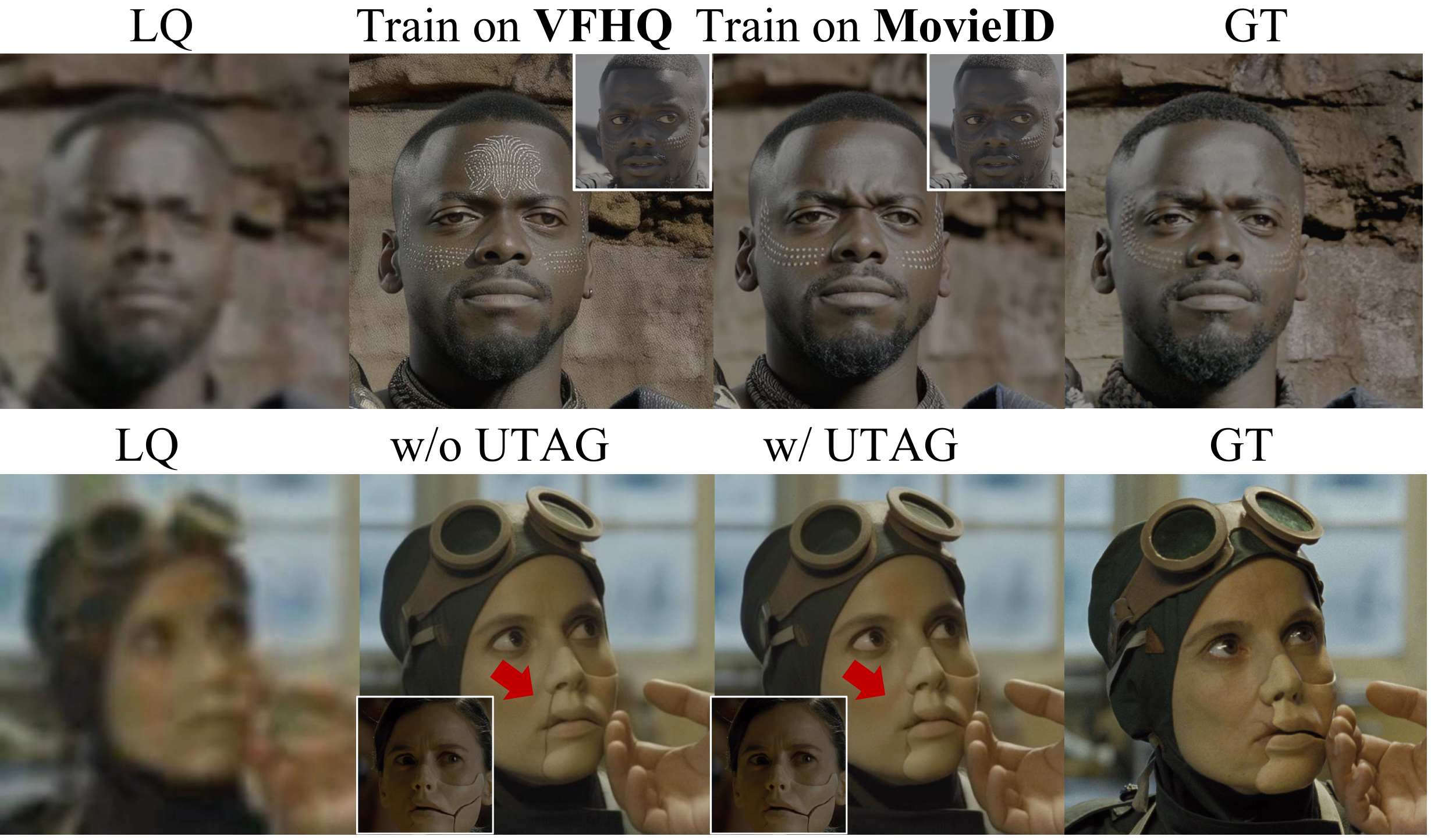}
    \vspace{-0.5em}
    \caption{Visual ablation comparison demonstrating the effectiveness of MovieID-Train and the proposed UTAG. }
  \label{fig:necessity_of_movieid}
  \vspace{-1em}
\end{figure}

\subsection{Evaluation without Reference Images}
Tab.~\ref{tab:vfhq} shows the quantitative comparison on the public VFHQ-Test~\cite{VFHQ}. Note that there are no reference images available on VFHQ-Test. Despite the absence of reference images, the results still show that RestoreAnyone achieves the overall best performance in both visual quality and identity consistency. While PGTFormer~\cite{PGTFormer} yields high score on SSIM~\cite{SSIM}, LPIPS~\cite{LPIPS} and IDS, it fails to maintain the frame-level image quality (MANIQA~\cite{MANIQA}) and the overall video coherence (FVD~\cite{FVD}). As shown in the qualitative comparison in Fig.~\ref{fig:comp_vfhq}, RestoreAnyone exhibits higher quality than existing FVR methods with more high-frequency details generated, while achieving more coherent and reasonable face reconstruction than existing FIR methods. 

\subsection{More Visual Comparisons} 
We present more visual results on the synthetic MovieID-Test and MovieID-Real in Fig.~\ref{fig:more_comp_syn} and Fig.~\ref{fig:more_comp_real}, respectively. Numerous examples demonstrate the strong reference-following capability of RestoreAnyone in restoration, producing realistic and natural results. The visual results further demonstrate RestoreAnyone’s ability to accurately follow non-facial regions, such as hat decorations, as illustrated in the second example of Fig.~\ref{fig:more_comp_real}, where the golden ornamental patterns on the hat are fully restored.

Furthermore, we demonstrate that the proposed RestoreAnyone can serve as a plug-and-play face restoration module for general VR or IR methods, as illustrated in Figs.~\ref{fig:fix_general_b}, \ref{fig:fix_general_c} and \ref{fig:fix_general_a}. Inspired by general-scene pipeline in FIR~\cite{GFPGAN}, we introduce SAM3~\cite{sam3} to segment all facial regions in videos, and warp them back after Ref-FVR restoration.

\subsubsection{Robustness on Non-standard Faces } 
As analyzed in a prior work~\cite{VFRxBenchmark}, it is common to see that current FIR and VR methods fail on non-standard faces, e.g. non-standard facial motions with side/occluded faces. We validate the robustness of our method on various motions and occlusions. As shown in Fig.~\ref{fig:motion_robustness}, our proposed method yields superior results on these hard cases. Furthermore, we discover that our method is robust on side faces even when the reference images are given as full faces. This robustness greatly expands the generality of our method.

\subsection{More Ablation Study Results}

\begin{table}[t]
    \small
    \centering
    \setlength\tabcolsep{1pt}
    \caption{Investigation of reference vision encoders along with integration mechanisms.}
    \vspace{-0.5em}
    \label{tab:control_vision_encoder}
    \begin{tabular}{cccccc}
\toprule
$\mathcal{E}'$ & \textbf{Integration}    & \textbf{LPIPS}↓  & \textbf{IDS}↑   & $\phi(\textbf{IDS})$↑  & \textbf{FVD}↓    \\
\hline
ArcFace                           & \multirow{3}{*}{cross-attn}     & 0.344~                   & 0.744~                   & 67.9~                   & 98.1~                    \\
CLIP                              &                                 & 0.343~                   & 0.748~                   & 66.7~                   & 97.7~                    \\
VAE                               &                                 & 0.343~                   & 0.749~                   & 68.9~                   & 115.5~                   \\ 
\hline
ArcFace                           & \multirow{3}{*}{reference-attn} & 0.343~                   & 0.740~                   & 64.0~                   & 130.9~                   \\
CLIP                              &                                 & 0.352~                   & 0.746~                   & 66.0~                   & 120.1~                   \\
VAE                               &                                 & 0.347~                   & 0.757~                   & 71.1~                   & \textcolor{blue}{96.2~}  \\ 
\hline
ArcFace                           & \multirow{3}{*}{token-concat}   & 0.334~                   & \textcolor{blue}{0.800~} & \textcolor{blue}{82.8~} & 101.8~                   \\
CLIP                              &                                 & \textcolor{blue}{0.341~} & 0.749~                   & 68.1~                   & 118.3~                   \\
VAE                               &  & 0.329                    & 0.797~ & 82.1~           & 108.1~                   \\
\hline
VAE                               &         {temporal-concat}                       & \textcolor{red}{0.325~}  & \textcolor{red}{0.855~}  & \textcolor{red}{95.5~}  & \textcolor{red}{89.9~}   \\
\bottomrule
\end{tabular}
    \vspace{-1em}
\end{table}

\subsubsection{Effect of different vision encoders} 
As shown in Tab.~\ref{tab:control_vision_encoder}, we investigate the effect of different vision encoders across different integration mechanisms. 
Along the axis of the vision encoder $\mathcal{E}'$, a VAE encoder achieves the best overall performance across different integration mechanisms. When fixing $\mathcal{E}'$ as VAE, temporal concatenation ranks top-1 in different integration mechanisms.

\subsubsection{Effect of text prompt}
We investigate the effect of text prompt and present the quantitative results in Tab.~\ref{tab:effect_prompt}. Without a descriptive text prompt (setting to an empty string), our proposed method shows a slightly degraded performance, but demonstrates robust performance regarding the identity consistency rate $\phi_{\xi}(\text{IDS})$.

\subsubsection{Visual Results of UTAG and MovieID-Train Effectiveness } 
Fig.~\ref{fig:necessity_of_movieid} provides qualitative evidences of both effectiveness of MovieID and the proposed UTAG module. 
The first row in the figure shows the impact of MovieID. Compared to a model trained on the VFHQ, a model trained on MovieID exhibits significantly clearer and more correct facial details and superior identity consistency. The visual improvements confirm that a more diverse reference pool is crucial for boosting real-world generalization, allowing the model to better handle real-world reference images. 
The second row shows effectiveness of proposed UTAG module. With UTAG module, RestoreAnyone demonstrates its ability to adaptively follow references and yield more consistent restoration results.

\begin{table}[t]
    \small
    \centering
    \setlength\tabcolsep{1pt}
    \caption{Effect of the number of reference images.}
    \label{tab:effect_ref_num}
    \begin{tabular}{cccccccc} 
\toprule
                   & \textbf{PSNR}↑ & \textbf{SSIM}↑ & \textbf{LPIPS}↓ & \textbf{MANIQA↑} & \textbf{FVD↓} & \textbf{IDS↑} & $\phi$(\textbf{IDS})↑  \\ 
\hline
BaseModel & 29.966~        & 0.803~         & 0.346~          & 0.432~           & 131.4~       & 0.737~        & 66.3~          \\
w/o ref.  & 30.522~        & 0.815~         & 0.339~          & 0.431~           & 121.3~       & 0.744~        & 65.4~          \\
w/ 1-ref. & 30.570~        & 0.813~         & 0.332~          & 0.429~           & 104.0~       & 0.810~        & 88.7~          \\
w/ 3-ref. & 30.654~        & 0.815~         & 0.326~          & 0.418~           & 107.4~       & 0.836~        & 91.7~          \\
{w/ 5-ref.} & 30.770~        & 0.818~         & 0.322~          & 0.421~           & 97.8~        & 0.855~        & 96.1~          \\
\bottomrule
\end{tabular}
\end{table}

\subsubsection{Effect of the Number of Reference Images}
The main paper reports the plot of effect of reference image number $K$ on the performance of RestoreAnyone in Fig.~\ref{fig:effect_ref_num}. We further present the quantitative results in Tab.~\ref{tab:effect_ref_num}. As shown, increasing the number of reference images gradually improves overall performance. These results suggest that additional references can provide more information.

\begin{figure}[t]
    \centering
    \vspace{-0.7em}
    \includegraphics[width=0.9\linewidth]{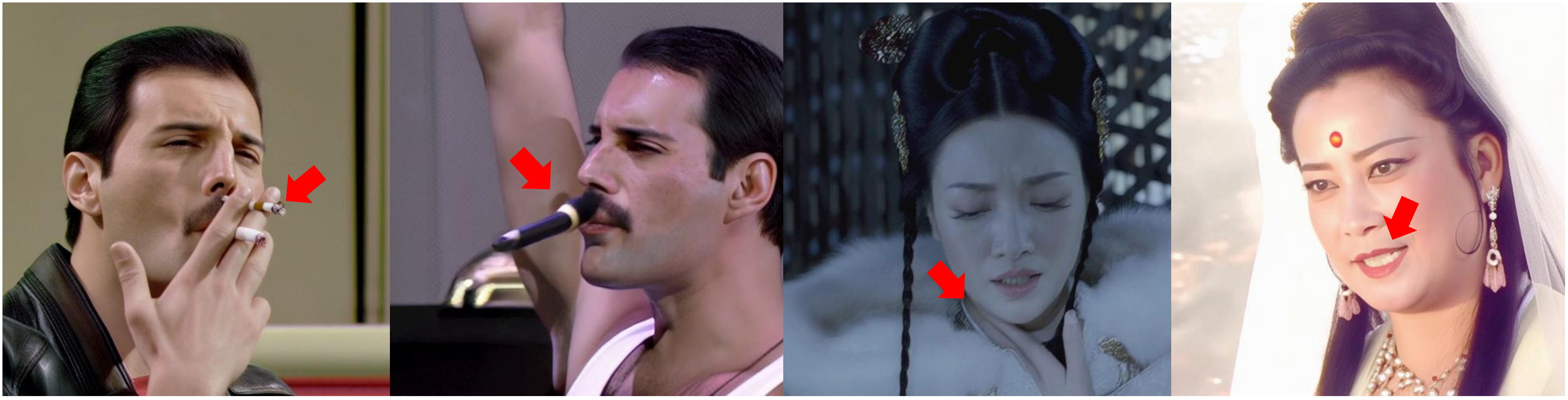}
    \vspace{-0.5em}
    \caption{Failure cases of the proposed RestoreAnyone. Our proposed RestoreAnyone is built upon Wan2.1-1.3B~\cite{Wan2.1}, and may inherit its limitations, particularly the commonly observed physically implausible generation errors. Still, we only observe a very limited number of these failure cases in our tests.}\label{fig:limitation}
    \vspace{-1em}
\end{figure}

\subsection{Discussion}

\subsubsection{Potential Social Impacts}
The facial content is often associated with personal privacy issues, thus any related artificial intelligence application is inherently exposed the risk to misuse. Our reference-based FVR application may be misused by deliberately imposing corruption on face videos and assigning different reference images for malicious face swapping. For Ref-FVR restoration model, the editing will not be particularly drastic when the facial structure is still guided and constrained by a lightly-degraded LQ video input. When additional degradation is manually introduced into the LQ video, however, the model tends to rely more heavily on the reference images. In addition, adaptation of the model to an inpainting model may further increase the risk to malicious use. At the same time, the method could be misused to recover intentionally blurred faces of victims or offenders, potentially enabling malicious intent.

\subsubsection{Limitations}
Our proposed RestoreAnyone is built upon Wan2.1-1.3B~\cite{Wan2.1}, and may inherit its limitations, particularly the commonly observed physically implausible generation errors. For example, there is still temporal flickering in complex textures such as stripes and patterns on clothing. Also, human teeth or hands may sometimes fail to maintain reasonable or temporally consistent physical shapes. We show the failure cases in Fig.~\ref{fig:limitation}. Still, we only observe a very limited number of these failure cases. 
In addition, our method may perform poorly when input data significantly differ from the training distribution of Wan2.1-1.3B or distribution of our MovieID-Train.

\subsubsection{Future Directions}
We handle general-scene video face restoration following a similar pipeline used in~\cite{GFPGAN}. This pipeline still requires face segmentation and may suffer from flickering when warping restored face clip back. Therefore how to integrate this complicated pipeline into a single end-to-end model may be a promising future direction.

\clearpage  


%
%
\bibliographystyle{splncs04}
\bibliography{main}
\end{document}